\documentclass[letterpaper]{article} 
\usepackage[ccby]{aaai2027}  
\usepackage[hyphens]{url}  
\usepackage{graphicx} 
\usepackage{natbib}  
\usepackage{caption} 
\usepackage{algorithm}
\usepackage{algorithmic}
\usepackage{amsmath}
\usepackage{amssymb}
\usepackage{multirow}
\usepackage{colortbl}
\newcommand{\best}[1]{\textbf{#1}}

\usepackage{newfloat}
\usepackage{listings}
\DeclareCaptionStyle{ruled}{labelfont=normalfont,labelsep=colon,strut=off} 
\floatstyle{ruled}
\newfloat{listing}{tb}{lst}{}
\floatname{listing}{Listing}

\usepackage{booktabs}

\title{Uncertainty-Guided Geo-Evidence Agentic Reranking for Ground-to-Satellite Geo-Localization with Limited Field of View}
\author{
    Hongyang Zhang\textsuperscript{\rm 1}%
    \thanks{Equal contribution, \textsuperscript{$\dagger$}corresponding author.},
    Hongrui Yin\textsuperscript{\rm 1}\footnotemark[1],
    Maonan Wang\textsuperscript{\rm 2},
    Ziyi Wang\textsuperscript{\rm 1},
    Man On Pun\textsuperscript{\rm 1}\textsuperscript{$\dagger$}
}
\affiliations{
    \textsuperscript{\rm 1}School of Science and Engineering, The Chinese University of Hong Kong (Shenzhen)\\
    \textsuperscript{\rm 2}Department of Mechanical and Automation Engineering, The Chinese University of Hong Kong\\
    \{hongyangzhang1, hongruiyin\}@link.cuhk.edu.cn,
    simonpun@cuhk.edu.cn
}

\newcommand{\promptblock}[2]{%
\noindent\colorbox{gray!12}{%
\parbox{0.95\linewidth}{%
\vspace{1.5mm}
\fontsize{9.4pt}{12.6pt}\selectfont\raggedright
\textbf{#1}\par\vspace{0.8mm}%
\itshape #2%
\vspace{1.5mm}}}}

\begin{document}

\maketitle

\begin{abstract}
Limited field-of-view (FoV) cross-view geo-localization (CVGL) matches partial ground-view observations with satellite imagery. Existing representation learning methods may lose robustness as FoV decreases. The ground-truth match often remains among the top k candidates, but distinguishing it from visually similar distractors under incomplete evidence remains challenging. We propose Geo-Evidence Agentic Reranking (GEAR), a training-free framework combining visual retrieval with agentic reranking. GEAR integrates visual perception and geo-contextual evidence from VLMs into a unified belief and quantifies epistemic uncertainty from insufficient or conflicting evidence and aleatoric uncertainty from ranking ambiguity. These signals determine routing: Easy-Stable queries are reranked via belief decision, while High-Uncertainty cases are processed by evidence-guided agentic reranking, which verifies challengers and makes self-reflective decisions, refining results only with stronger support. Experiments on University-1652, CVUSA, and CVACT demonstrate that GEAR achieves superior performance and consistent gains under diverse FoV settings, offering a new research perspective for robust limited-FoV CVGL.
\end{abstract}


\section{Introduction}

Cross-view geo-localization (CVGL) identifies a ground-view image by retrieving its corresponding satellite image from a geo-reference gallery in a GPS-denied environment~\cite{r71,r74,r75}. It is a fundamental localization task applied in autonomous driving~\cite{r17}, robot navigation~\cite{r18}, and augmented reality~\cite{r19}. In real-world scenarios, ground queries are often captured by vehicle-mounted sensors or mobile devices with limited field of view (FoV), rather than panoramic cameras. Such query images offer partial and orientation-dependent observations, resulting in insufficient cross-view correspondence for CVGL.

\begin{figure}[t!]
\centering
\includegraphics[width=0.98\linewidth]{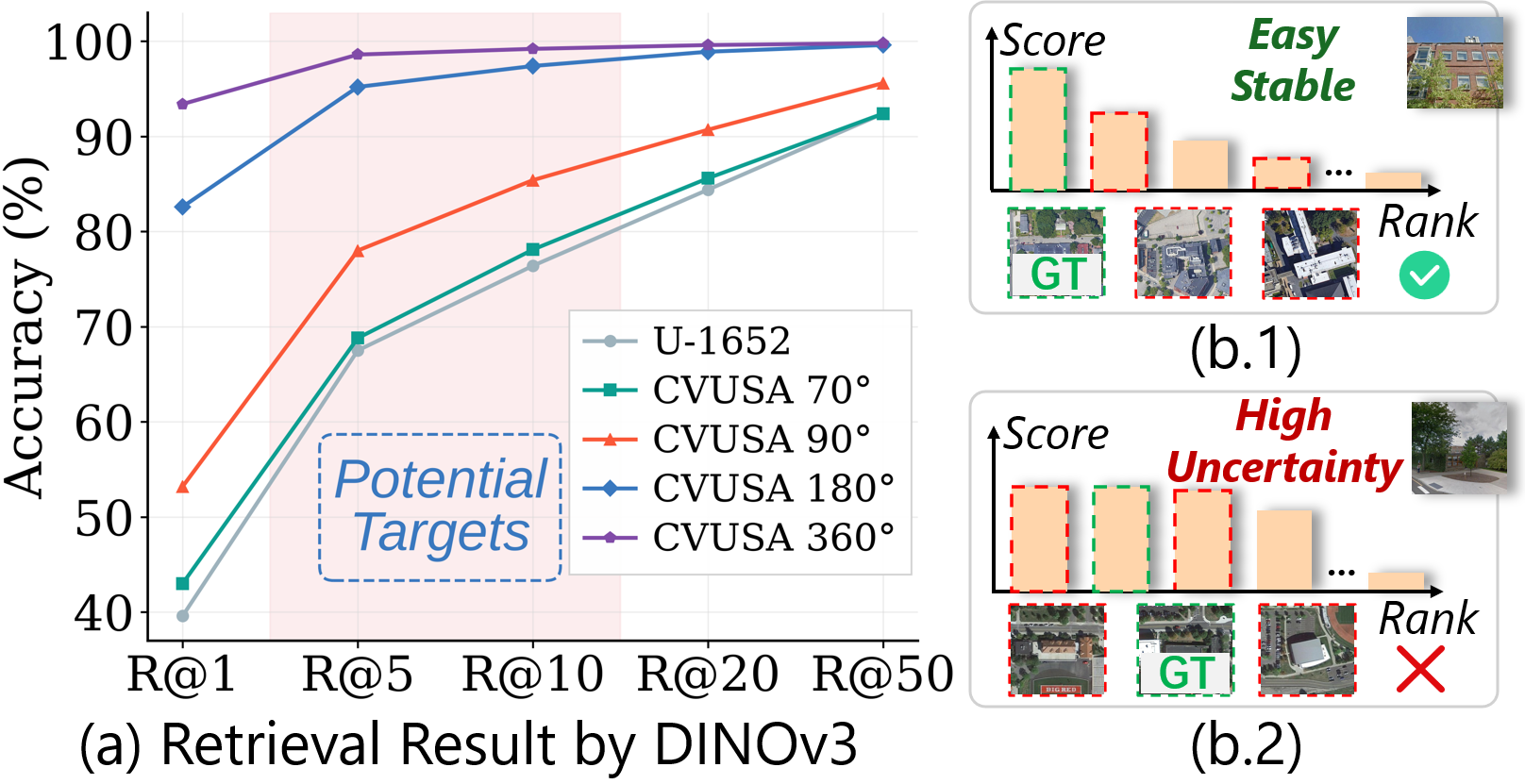}
\caption{Illustration of our motivation. (a) For most queries misranked at the top 1 by the VP model DINOv3~\cite{r3}, the ground-truth match remains within the top $k$ candidates ($k\in[2,15]$), making it reliable through agentic reranking. (b) The candidate predictions typically exhibit two cases: \textbf{Easy-Stable} samples, where the ground truth ranks with a clear margin, and \textbf{High-Uncertainty} samples, where visually similar candidates cause ranking ambiguity.}
\label{fig:intro}
\end{figure}

Existing limited-FoV methods improve performance through patch-level alignment, representation learning, or continual learning~\cite{r7,r8,r9}. Nevertheless, restricted observations provide insufficient evidence to recognize visually similar candidates with distinct geographic identities, thereby increasing predictive uncertainty~\cite{r14}. As shown in Figure~\ref{fig:intro}(a), reducing the FoV degrades the R@1 performance of the visual perception (VP) model, while the ground-truth match often remains within the retrieved top $k$ candidates. This observation reveals a critical challenge in limited-FoV CVGL: although the ground-truth match is successfully recalled, distinguishing it from visually similar distractors requires fine-grained candidate-level reasoning, motivating a dedicated reranking mechanism for reliable and robust CVGL.

Vision-Language Models (VLMs)~\cite{r10,r13,r15} support semantic reasoning, particularly in multimodal retrieval~\cite{r72,r73}, motivating their use for geo-contextual evidence extraction through Chain-of-Thought (CoT) reasoning. While existing CVGL methods capture structural cues through visual representation learning~\cite{r63,r64}, VLMs enable explicit semantic reasoning over road topology, building layouts, and relative spatial relations that are less sensitive to appearance variations (e.g., illumination and color). However, applying multi-modal reasoning to the entire satellite gallery is computationally prohibitive, while VLM predictions remain vulnerable to low-resolution images and hallucinated cues~\cite{r16}. Therefore, the top $k$ candidates retrieved by the VP model provide a set of necessary and computationally tractable candidates for subsequent reasoning of the VLM CoT.

Figure~\ref{fig:intro}(b) reveals two cases: \textit{Easy-Stable} samples are supported by confident evidence, whereas \textit{High-Uncertainty} cases arise from conflicting evidence and visually similar candidates. This distinction motivates uncertainty routing that selectively performs the agentic reranking strategy for High-Uncertainty queries. Although recent geo-localization agents further highlight the promise of adaptive reasoning and multi-step verification~\cite{r20,r21}, they still lack an explicit uncertainty-aware mechanism for identifying ambiguous predictions that require additional verification. Based on the above observations, we introduce \textbf{G}eo-\textbf{E}vidence \textbf{A}gentic \textbf{R}eranking (\textbf{GEAR}), a training-free uncertainty-aware agentic reranking paradigm for limited-FoV CVGL, requiring no task-specific training or fine-tuning. Rather than applying costly reasoning for all candidates, GEAR selectively reexamines ambiguous candidates while preserving reliable predictions for reranking.

Specifically, we retain the pretrained visual perception model for efficient top $k$ candidate retrieval and extract complementary geo-contextual evidence through CoT Reasoning. GEAR first fuses the predictions from the above process through entropy-aware evidence aggregation, and then applies Subjective Opinion Theory (SOT) based uncertainty routing to distinguish Easy-Stable queries from those affected by insufficient evidence or intrinsic candidate ambiguity. High-Uncertainty queries are further processed by Evidence-Guided Agentic Reranking, where a competitive challenger is proposed through pairwise comparison and verified against the original hypothesis using local structural and textual semantic evidence. The final predictions are produced through the self-reflective decision, and they are only revised with stronger evidential support. 

Overall, our contributions can be summarized as below:
\begin{itemize}
\item To the best of our knowledge, GEAR is the first training-free framework to systematically explore agentic reranking for limited-FoV CVGL.
\item We propose an uncertainty routing mechanism that estimates uncertainty from multi-source evidence and intrinsic candidate ambiguity. High-Uncertainty predictions are then selectively reexamined through agentic reranking, comprising challenger proposal, evidence verification, and self-reflective decision.
\item Extensive experiments on the three benchmarks demonstrate the effectiveness and robustness of GEAR, with consistent gains across diverse limited-FoV settings.
\end{itemize}

The remainder of this paper is organized as follows: Section~2 presents the proposed GEAR method, and Section~3 reports extensive experiments. Related work on limited-FoV CVGL and multi-modal reasoning for geo-localization is discussed in the Appendix.

\section{Method}

\subsection{Problem Formulation and Overview}
In conventional CVGL, the goal is to retrieve a satellite gallery image corresponding to a street-view query $I_{q_i}$ from $\mathcal{G}=\{I_{g_j}\}_{j=1}^{N_g}$ with $N_g$, and obtain the Top $ k$ retrieval candidates using a visual-perception (VP) model. VLMs provide interpretable reasoning for fine-grained perception, but processing the entire gallery is impractical under limited context. Since most potential matches lie within the top $k$ candidates in limited-FoV CVGL, we formulate the task as an uncertainty-aware agentic reranking process over the top $k$ candidates retrieved by the VP model.

We propose a \textit{training-free VLM Agent} under an agentic reranking geo-localization paradigm, which contains two main parts: \textit{Geo-Contextual Evidence Bank} and \textit{Uncertainty-Aware Agentic Reranking}.

\begin{figure*}[htbp]
\centering
\includegraphics[width=0.98\linewidth]{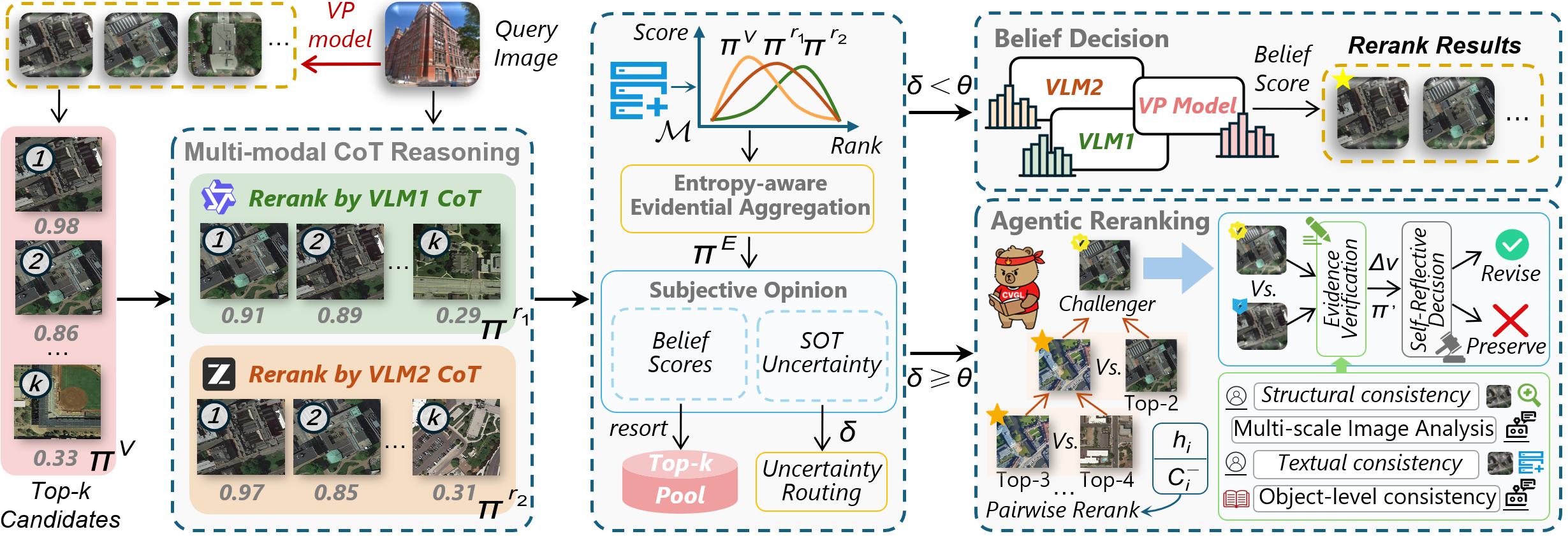}
\caption{Overview of the proposed GEAR framework for limited-FoV CVGL. (a) A pretrained VP model retrieves the top $ k$ satellite candidates, while VLMs generate complementary multi-modal evidence through CoT reasoning, which is then stored in the Geo-Contextual Evidence Bank; (b) The multi-source scores are fused for SOT-based uncertainty routing; (c) \textit{Easy-Stable} cases use belief decision for reranking, whereas \textit{High-Uncertainty} samples are fed into the evidence-guided agentic reranking process through challenger proposal, evidence verification, and self-reflective decision to refine the final prediction.}
\label{fig:overview}
\end{figure*}

\subsection{Geo-Contextual Evidence Bank}
\subsubsection{Visual Perception-based CVGL}
The cross-view images are first encoded by the pretrained VP model to obtain the corresponding visual features of each view: $Z_q=\{z_{q_i}\}^{N_q}_{i=1} \in \mathbb{R}^{N_q\times d}$ and $Z_g=\{z_{g_j}\}^{N_g}_{j=1} \in \mathrm{R^{N_g\times d}}$ ($N_q$ and $N_g$ are the total number of query and gallery images).

Given the visual features $Z_q$ and $Z_g$, the visual perception score $p^{v}_{ij} = \cos(z_{q_i},z_{g_j})$ between the $i$-th query and the $j$-th sample in gallery set is computed via cosine similarity. Then, the top $ k$ candidates in the $i$-th query are obtained as:
\begin{equation}
\mathcal{C}_i
=
\operatorname{Top}_{j}
\left(
p^{v}_{ij};k
\right).
\end{equation}

\subsubsection{Multi-modal CoT Reasoning based CVGL}
Multi-modal CoT Reasoning is introduced to mine evidence for limited-FoV CVGL. The VLMs are guided by the CoT cues (e.g., road topology and relative spatial relations), which are more reliable than simple captions (e.g., color, objects). The process performs step-by-step reasoning with a geospatial expert role over the query images and identifies potentially geospatial evidence via VLMs~\cite{r26, r27}. Then, each VLM's output is compressed into the query-view text $T_q^{(r_n)}$ ($n\in\{1,\ldots,N\}$ with $N$ VLMs), which only preserves discriminative view-consistent textual cues.

A VLM Reranker $P_{\mathrm{vr}}(\cdot)$ is employed to estimate multi-modal semantic rerank scores via pointwise reranking, using the prompt: \textit{“Does this candidate satellite image depict the same location as the query image? Answer Yes or No.”} For query image $I_{q_i}$ and satellite candidate $I_g^j$, the VLM Reranker jointly leverages the query image and the $n$-th CoT cues $T_{q_i}^{(r_n)}$ to predict the multi-modal rerank score:
\begin{equation}
p_{ij}^{(r_n)}
=
P_{\mathrm{vr}}
\left(
\mathrm{yes}
\mid
I_{q_i}, I_{g_j}, T_{q_i}^{(r_n)}
\right).
\end{equation}

The VLM Reranker predicts the matching probability from the image pair and CoT cues (see Appendix for details). Then, the top $ k$ candidates, CoT cues, and VLM rerank scores are organized into the Geo-Contextual Evidence Bank $\mathcal{M}_i$:
\begin{equation}
\mathcal{M}_i=
\left\{
I_{q_i},
\left\{
I_{g_j},p_{ij}^v,
\left\{T_{q_i}^{(r_n)},p_{ij}^{(r_n)}\right\}_{n=1}^{N}
\right\}_{j\in\mathcal{C}_i}
\right\}.
\end{equation}



\subsection{Uncertainty-Aware Agentic Reranking}
Although VLM CoT evidence complements visual perception, ambiguous observations can trigger incomplete reasoning and amplify mistakes. Inspired by recent VLM agents~\cite{r46,r50}, we introduce an uncertainty-aware framework that applies evidence mining and selective reasoning for reranking.

\subsubsection{SOT-based Uncertainty Routing.}
Subjective Opinion Theory (SOT)~\cite{r62} has been widely used to quantify belief and epistemic uncertainty~\cite{r24, r54}. Therefore, we formulate uncertainty routing as a reliability-aware belief diagnosis problem for limited-FoV CVGL. The agent integrates multi-source evidence from the Geo-Contextual Evidence Bank into a unified belief and estimates its uncertainty, routing two cases for the queries along different decision paths rather than uniformly selecting the highest-scoring candidate.

We construct multi-source beliefs over the top $k$ candidates in the evidence bank $\mathcal{M}$. Let $z\in\mathcal{Z}=\{v,r_1,\ldots,r_N\}$ index the visual perception and VLM CoT sources. Each source is converted into an evidential score $\pi_{ij}^{z}$ as below:
\begin{equation}
\pi_{ij}^{z}
=
\frac{\exp(p_{ij}^{z}/\tau_z)}
{\sum_{t=1}^{k}\exp(p_{it}^{z}/\tau_z)},
\end{equation}
where $\tau_z$ denotes the temperature of source $z$.

To adaptively balance source reliability, we follow multi-source entropy-aware fusion methods~\cite{r44} to obtain the confidence weight of each source:
\begin{equation}
\small
H_i^{z}
=
-\frac{1}{\log k}
\sum_{j=1}^{k}\pi_{ij}^{z}\log\pi_{ij}^{z},
\;
w_i^z
=
\frac{1-H_i^z+\epsilon}
{\sum_{c\in\mathcal{Z}}
\left(1-H_i^c+\epsilon\right)},
\label{eq:5}
\end{equation}
where $\epsilon$ is a smoothing constant ($\epsilon$ is $10^{-8}$).

We adopt an entropy-aware evidential aggregation strategy, and the fused evidence score is finally obtained as:
\begin{equation}
\pi_{ij}^{E}=w_i^v\pi_{ij}^{v}+\sum_{n=1}^{N}w_i^{r_n}\pi_{ij}^{r_n}.
\end{equation}

To distinguish correctable evidence deficiency from intrinsic retrieval ambiguity, we decompose uncertainty into two complementary sources~\cite{r51}. Following the standard taxonomy of predictive uncertainty, \textit{epistemic uncertainty} reflects insufficient or conflicting multi-source evidence and is represented by the SOT uncertainty mass, whereas \textit{aleatoric uncertainty} captures residual ambiguity among visually similar candidates and is approximated from the dispersion of the fused belief.

We estimate the evidence reliability $\rho_i$ of $\pi_i^{E}$ jointly considering source confidence and cross-source consistency:
\begin{equation}
\rho_i
=
\left(1-\bar{H}_i\right)
\left(1-\bar{D}_i\right),
\label{eq:reliability}
\end{equation}
where $\bar{H}_i=\frac{1}{|\mathcal{Z}|}\sum_{z\in\mathcal{Z}}H_i^z$ is the mean normalized source entropy and $\bar{D}_i=\frac{1}{N}\sum_{n=1}^{N}\bar{D}_{\mathrm{JS}}
(\pi_i^{v}\Vert\pi_i^{r_n})$ is the mean normalized Jensen-Shannon divergence~\cite{r53} between VP distribution and CoT distributions. A larger $\rho_i$ indicates more confident and consistent multi-source evidence.

Specifically, insufficient or conflicting multi-source evidence is modeled through the Subjective Opinion Theory. To model epistemic uncertainty in the fused distribution, we construct a reliability-calibrated evidence vector $e_{ij}$:
\begin{equation}
e_{ij}
=
S_i\pi_{ij}^{E},\quad \text{where} \; S_i = \kappa\rho_i
\label{eq:10}
\end{equation}
where $S_i$ denotes the evidence strength of the $i$-th query and $\kappa$ is the reliability-calibrated coefficient.

Following the SOT formulation, the evidence vector $\mathbf{e}_i$ induces an opinion $\boldsymbol{\omega}_i=(\mathbf{b}_i,u_i,\mathbf{a}_i)$, where $\mathbf{b}_i$, $u_i$, and $\mathbf{a}_i$ denote the belief masses, uncertainty mass, and base-rate distribution, respectively. Assuming a uniform base rate over the Top $ k$ candidates, with $a_{ij}=1/k$ for all $j\in\mathcal{C}_i$, the corresponding opinion is given by:
\begin{equation}
b_{ij}
=
\frac{e_{ij}}
{k+\sum_{t=1}^{k}e_{it}},
\;
u_i
=
\frac{k}
{k+\sum_{t=1}^{k}e_{it}},
\end{equation}
where $b_{ij}$ is the belief score which quantifies the evidential support for candidate $j$, while $u_i$ captures the epistemic uncertainty $U_i^{\mathrm{epi}}$ caused by insufficient evidence. The equation satisfies the formulation: $\sum_{j=1}^{k}b_{ij}+u_i=1$.

To further capture the intrinsic ambiguity caused by visually indistinguishable candidates, we follow the prior research~\cite{r43} that employs the normalized Brier entropy of the fused evidence score as a compact proxy for aleatoric uncertainty $U_i^{\mathrm{ale}}$:
\begin{equation}
U_i^{\mathrm{ale}}
=
\frac{k}{k-1}
\biggl(
1-\sum_{j=1}^{k}(\pi_{ij}^{E})^2
\biggr).
\end{equation}

Furthermore, we combine the two uncertainty components into a unified routing score $\delta_i$:
\begin{equation}
\delta_i=
\alpha U_i^{\mathrm{epi}}+
(1-\alpha) U_i^{\mathrm{ale}},
\label{eq:14}
\end{equation}
where $\alpha\in[0,1]$ controls the relative contributions of the two uncertainty components. The $i$-th query is routed based on the corresponding uncertainty score:
\begin{equation}
\small
\mathcal{R}(i)=
\begin{cases}
\textit{High-Uncertainty}, &
\delta_i \geq \theta_r \ \lor\ M_i \geq \theta_{\max},\\[2pt]
\textit{Easy-Stable}, &
\mathrm{otherwise}.
\end{cases}
\label{eq:uncertainty_routing}
\end{equation}
where $M_i$ denotes the maximum value between $U_i^{\mathrm{epi}}$ and $U_i^{\mathrm{ale}}$, while $\theta_r$ is the uncertainty routing threshold and $\theta_{\max}$ prevents an extremely high individual uncertainty.

For \textit{Easy-Stable} cases, the belief scores provide significant and confident evidential support for the retrieved top $k$ candidates. We therefore directly rerank the candidate set $\mathcal{C}_i$ according to the corresponding belief scores. The final prediction result $\hat{y}_i$ is defined as below:
\begin{equation}
\hat{y}_i
=
\operatorname{Top}_{j\in\mathcal{C}_i}
\left(
b_{ij}; k
\right),
\end{equation}
where $\hat{y}_i$ denotes the reranked top $k$ candidates ordered by the belief scores.

In addition, \textit{High-Uncertainty} cases are instead forwarded to the subsequent agentic reranking process.

\subsubsection{Evidence-Guided Agentic Reranking.}
Recent self-reflective VLM agents improve decision reliability through evidence-grounded hypothesis reassessment, where initial predictions are verified before conservative revision~\cite{r49,r47}. Motivated by this, we introduce an evidence-guided agentic reranking module for \textit{High-Uncertainty} cases. The strategy forms a closed-loop process that proposes a competitive challenger, compares its evidence against the initial hypothesis, and revises the prediction only when evidence verification provides stronger support and reduces uncertainty.

Given the belief scores $\mathbf{b}_i$ of the top $k$ candidates, the initial hypothesis $h_i$ is defined as follows:
\begin{equation}
h_i=\arg\max_{j\in\{1,\ldots,k\}} b_{ij}.
\label{eq:initial_hypothesis}
\end{equation}

\paragraph{Tree-Structured Challenger Proposal.}
The agent constructs a challenger pool $\mathcal{C}_i^{-}$ by retaining the top $L+1$ $(L < k)$ candidates with the belief scores $b_{ij}$ and excluding the initial hypothesis $h_i$:
\begin{equation}
\small
\mathcal{C}_i^{-}
=
\operatorname{Top}_{L+1}
\left(b_{ij}\right)
\setminus
\left\{h_i\right\},
\label{eq:challenger_pool}
\end{equation}
Conditioned on the limited-FoV query, the VLM reranker employs pairwise comparisons and recursively promotes the winners through a tree-structured tournament:
\begin{equation}
\small
\bar{\mathcal{C}}_i^{-}
=
\operatorname{TreePairwiseRank}
\left(
I_{q_i},
\left\{I_{g_j}\mid j\in\mathcal{C}_i^{-}\right\}
\right).
\label{eq:tree_pairwise}
\end{equation}

The tournament winner is $\tilde{h}_i=\operatorname{Top}(\bar{\mathcal{C}}_i^{-};1)$, which is selected as the challenger for subsequent process.

\paragraph{Evidence Verification and Self-Reflective Decision.}
For the challenger $\tilde{h}_i$ and the initial hypothesis $h_i$, the agent retrieves the corresponding evidence from the Geo-Contextual Evidence Bank $\mathcal{M}_i$. Their evidential supports are examined from two complementary perspectives:
\begin{equation}
\small
\left\{
\begin{aligned}
\mathrm{Loc}_i(h)
&=
\Psi_{\mathrm{loc}}
\left(
I_{q_i},I_{g_h}
\right),\\
\mathrm{Sem}_i(h)
&=
\Psi_{\mathrm{sem}}
\left(
I_{q_i},I_{g_h},
\left\{T_{q_i}^{(r_n)},p_{ih}^{(r_n)}\right\}_{n=1}^{N}
\right),
\end{aligned}
\right.
\label{eq:evidence_verification}
\end{equation}
where $\Psi_{\mathrm{loc}}$ examines local structural multi-scale visual consistency, while $\Psi_{\mathrm{sem}}$ evaluates compatibility with the cross-view textual evidence to assess object-level consistency (the implementation details are provided in the Appendix).

Subsequently, they are aggregated to quantify the relative evidential support for the challenger:
\begin{equation}
\small
\left\{
\begin{aligned}
\mathcal{V}_i(h)
&=
\Phi\left(
\mathrm{Loc}_i(h),\mathrm{Sem}_i(h)
\right),\\
\Delta\mathcal{V}_i
&=
\mathcal{V}_i(\tilde{h}_i)
-
\mathcal{V}_i(h_i),
\end{aligned}
\right.
\label{eq:verification_gain}
\end{equation}
where $\Phi(\cdot,\cdot)$ denotes the evidence aggregator using equal-weight averaging (See Appendix for more details). 

The fused evidence distribution is then updated according to the relative verification gain:
\begin{equation}
\small
\pi_{ij}^{+}
=
\frac{
\pi_{ij}^{E}
\exp\!\left[
\Delta\mathcal{V}_i
\left(
\mathbb{I}(j=\tilde{h}_i)
-
\mathbb{I}(j=h_i)
\right)
\right]
}{
\sum_{t=1}^{k}
\pi_{it}^{E}
\exp\!\left[
\Delta\mathcal{V}_i
\left(
\mathbb{I}(t=\tilde{h}_i)
-
\mathbb{I}(t=h_i)
\right)
\right]
}.
\label{eq:verified_posterior}
\end{equation}

The revised distribution $\boldsymbol{\pi}_i^{+}=\{\pi_{ij}^{+}\}_{j=1}^k$ represents the posterior belief conditioned on verification from the candidate ambiguity. The routing score $\delta_i^{+}$ are updated following Eqs.~\eqref{eq:5}-\eqref{eq:14}. The final prediction is defined by:
\begin{equation}
\small
\hat{y}_i=
\begin{cases}
\tilde{h}_i,
&
\Delta\mathcal{V}_i\geq\theta_v
\;\land\;
\delta_i^{+}<\delta_i,\\
h_i,
&
\mathrm{otherwise}.
\end{cases}
\label{eq:self_reflective_decision}
\end{equation}

Therefore, the challenger $\tilde{h}_i$ is accepted only when it receives sufficient evidence support and yields a lower uncertainty score, thereby protecting reliable initial predictions from harmful revisions.

For queries whose challengers satisfy the above criteria, it revises only the candidate subset $\mathcal{P}_i=\{h_i\}\cup\mathcal{C}_i^{-}$ involved in agentic reranking. The revised challenger is promoted to the top rank, and the remaining candidates in $\mathcal{P}_i$ are reordered according to the posterior verification scores $\boldsymbol{\pi}_i^{+}$, while candidates outside $\mathcal{P}_i$ preserve their original relative order. Otherwise, the initial ranking ordered by $b_{ij}$ is retained.

\begin{table*}[t]
    \centering

    \small
    \setlength{\tabcolsep}{3.2pt}
    \renewcommand{\arraystretch}{1.0}

    \begin{tabular}{@{}llc*{12}{c}@{}}
        \toprule
        \multirow{3}{*}{\textbf{Methods}}
        & \multirow{3}{*}{\textbf{Venue}}
        & \multirow{3}{*}{\shortstack{\textbf{Avg.}\\\textbf{R@1}}}
        & \multicolumn{6}{c}{\textbf{CVUSA}}
        & \multicolumn{6}{c}{\textbf{CVACT-Val}} \\
        \cmidrule(lr){4-9}
        \cmidrule(lr){10-15}

        &
        &
        & \multicolumn{3}{c}{FoV=$90^{\circ}$}
        & \multicolumn{3}{c}{FoV=$70^{\circ}$}
        & \multicolumn{3}{c}{FoV=$90^{\circ}$}
        & \multicolumn{3}{c}{FoV=$70^{\circ}$} \\
        \cmidrule(lr){4-6}
        \cmidrule(lr){7-9}
        \cmidrule(lr){10-12}
        \cmidrule(lr){13-15}

        &
        &
        & R@1 & R@5 & R@10
        & R@1 & R@5 & R@10
        & R@1 & R@5 & R@10
        & R@1 & R@5 & R@10 \\
        \midrule

        \rowcolor{black!8}
        \multicolumn{15}{c}{\textit{(a) Common CVGL Methods}} \\
        \addlinespace[1pt]

        Sample4Geo
        & ICCV'23
        & 32.27
        & 47.24 & 71.24 & 79.14
        & 36.77 & 62.20 & 71.92
        & 26.70 & 50.69 & 60.96
        & 18.37 & 38.88 & 48.98 \\

        MCCG
        & TCSVT'23
        & 12.84
        & 24.52 & 46.79 & 57.01
        & 19.59 & 39.69 & 49.67
        & 4.75 & 13.39 & 19.51
        & 2.50 & 7.71 & 11.32 \\

        MFGRN
        & ACM MM'24
        & 17.25
        & 30.25 & 58.82 & 70.44
        & 24.48 & 52.17 & 63.96
        & 8.59 & 22.64 & 31.75
        & 5.68 & 16.22 & 23.81 \\

        CVcities
        & JSTARS'24
        & 32.08
        & 43.65 & 69.86 & 78.80
        & 35.74 & 61.41 & 71.77
        & 27.44 & 56.85 & \underline{68.30}
        & 21.50 & 48.17 & 60.14 \\

        \addlinespace[1pt]
        \midrule

        \rowcolor{black!8}
        \multicolumn{15}{c}{\textit{(b) FoV-specific CVGL Methods}} \\
        \addlinespace[1pt]


        SEH
        & TIP'22
        & 11.29
        & 16.58 & 32.17 & 40.34
        & 7.82 & 18.84 & 25.59
        & 13.85 & 28.39 & 36.24
        & 6.91 & 16.46 & 22.28 \\

        ConGeo
        & ECCV'24
        & 41.25
        & 55.89 & 76.86 & 82.88
        & 51.47 & 73.58 & 80.20
        & 33.30 & 56.10 & 64.99
        & 24.35 & 45.14 & 54.34 \\

        HCL-Geo
        & AAAI'26
        & \underline{53.63}
        & \underline{75.20} & \underline{89.50} & --
        & \underline{68.30} & \underline{86.30} & \underline{89.55}
        & 37.59 & 57.71 & 65.47
        & \underline{33.44} & \underline{54.94} & \underline{62.60} \\

        W2W-BEV
        & NN'26
        & 41.17
        & 64.75 & 84.66 & 89.37
        & 43.33 & 68.73 & 77.41
        & 32.33 & 57.49 & 66.85
        & 24.28 & 47.70 & 58.16 \\

        SinGeo
        & CVPR'26
        & 49.93
        & 70.10 & 86.60 & \underline{91.00}
        & 58.00 & 78.10 & 83.90
        & \best{42.60} & \best{65.50} & \best{72.80}
        & 29.00 & 51.80 & 61.00 \\

        \midrule
        \textbf{GEAR}
        & Ours
        & \best{56.33}
        & \best{77.43} & \best{91.22} & \best{94.08}
        & \best{71.65} & \best{87.31} & \best{91.32}
        & \underline{39.73} & \underline{60.83} & \underline{68.30}
        & \best{36.50} & \best{57.23} & \best{64.52} \\

        \bottomrule
    \end{tabular}

    \caption{
        Performance (\%) on CVUSA and CVACT-Val under different FoV settings. Avg.\ R@1 denotes the average R@1 across all four scenarios. The best results are highlighted in \textbf{bold}, and the second-best results are \underline{underlined}.
    }
    \label{tab:fov_results}
\end{table*}

\section{Experiments}
\subsection{Datasets and Evaluation Protocol}
To demonstrate the effectiveness of GEAR, we benchmark on three common datasets, CVUSA~\cite{r39}, CVACT~\cite{r40}, and University-1652~\cite{r41} for limited-FoV evaluation. For CVUSA and CVACT, we follow the data partitioning protocol of ConGeo and generate Limited-FoV ground-view queries by cropping the panoramic images. In contrast, the street-view images in University-1652 are directly used as Limited-FoV queries without extra FoV cropping.

We evaluate retrieval performance using Recall@$K$ ($\mathrm{R}@K$), which measures whether the ground-truth satellite image appears among the top $k$ retrieved candidates. Following common practice, we set $K$ to $1$, $5$, and $10$. For University-1652, we additionally report average precision (AP) to evaluate the overall ranking quality.

\subsection{Implementation Details}
All experiments are conducted on a 24GB NVIDIA 4090 for the limited-FoV Ground-to-Satellite Matching task. The pre-trained HCL-Geo serves as the VP model for CVUSA and CVACT-Val, while DINOv3-Large Model extracts visual features for University-1652. For all datasets, the top 20 candidates ($k=20$) retrieved by the VP model are retained as the candidate pool. Qwen3-VL-8B and GLM-4.6V-Flash ($N=2$) are used for multi-modal CoT reasoning, while Qwen3-VL-Reranker-2B serves as the VLM reranker. In the SOT-based Uncertainty Routing stage, the temperature $\tau_z$ is uniformly set to $0.1$ for all evidence sources; the reliability-calibrated coefficient $\kappa$ and the balancing factor $\alpha$ are set to 40 and 0.5, respectively, while $\theta_r$ and $\theta_{max}$ are 0.3 and 0.45. For Evidence-Guided Agentic Reranking, we set $L=5$ in the Challenger Proposal process, and the evidence verification threshold $\theta_v$ in the final decision stage to 0.025. Additional model designs and other hyperparameter settings are provided in the Appendix.

\begin{table}[t]
    \centering
    \small
    \setlength{\tabcolsep}{5.5pt}
    \renewcommand{\arraystretch}{1.05}

    \begin{tabular}{@{}lcccc@{}}
        \toprule
        \textbf{Methods}
        & \textbf{Venue}
        & \textbf{R@1}
        & \textbf{R@5}
        & \textbf{AP} \\
        \midrule

        Sample4Geo
        & ICCV'23
        & 1.35
        & 4.76
        & -- \\

        MCCG
        & TCSVT'23
        & 0.97
        & 3.49
        & 2.01 \\

        MFGRN
        & ACM MM'24
        & 1.86
        & 4.92
        & 4.34 \\

        CVcities
        & JSTARS'24
        & 16.25
        & 33.54
        & \underline{20.73} \\

        Street2orbit$^{\dagger}$
        & WACV'26
        & \underline{25.57}
        & \underline{37.21}
        & -- \\

        \midrule
        \textbf{GEAR}
        & Ours
        & \best{45.33}
        & \best{68.93}
        & \best{55.79} \\

        \bottomrule
    \end{tabular}
    \caption{
        Comparison with SOTA methods on University-1652. The best results are
        \textbf{bold} and the second-best results are \underline{underlined}.
        $\dagger$ denotes the model using extra training data.
        }
    \label{tab2}
\end{table}

\subsection{Comparison with State-of-the-art Methods}
Quantitative comparisons with common CVGL methods~\cite{r29,r30,r31,r32} and limited-FoV approaches~\cite{r35,r7,r9,r61,r42} are summarized in Tables~\ref{tab:fov_results} and~\ref{tab2}. As shown in Table~\ref{tab:fov_results}, GEAR achieves the best performance on CVUSA under both limited-FoV settings. At $\mathrm{FoV}=90^\circ$, it surpasses HCL-Geo by 2.23 and 1.72 percentage points in $\mathrm{R}@1$ and $\mathrm{R}@5$, respectively. When the FoV decreases to $70^\circ$, GEAR maintains gains of 3.35\%, 1.01\%, and 1.77\%. On CVACT-Val, it remains competitive at $\mathrm{FoV}=90^\circ$ and achieves clearer advantages under the more challenging $\mathrm{FoV}=70^\circ$, improving the previous best results by 3.06\%, 2.29\%, and 1.92\%, respectively. These results demonstrate GEAR's effectiveness in identifying reliable cross-view correspondences from restricted visual observations.

As reported in Table~\ref{tab2}, GEAR achieves substantial improvements on University-1652 (Street$\to$Satellite). Compared with Street2orbit~\cite{r38}, which additionally uses extra training data, GEAR improves $\mathrm{R}@1$ from 25.57\% to 45.33\% and $\mathrm{R}@5$ from 37.21\% to 68.93\%, corresponding to gains of 19.76 and 31.72 points, respectively. It also achieves an AP of 55.79\%, exceeding the best previously reported result of 20.73\% by 35.06 percentage points. These results demonstrate the effectiveness of GEAR under severe viewpoint discrepancies.

\subsection{Ablation and Parameter Sensitivity}
\paragraph{Ablation on Main Components.}
\begin{table}[t]
    \centering
    \small
    \setlength{\tabcolsep}{5.5pt}
    \renewcommand{\arraystretch}{1.05}

    \begin{tabular}{@{}lcccc@{}}
        \toprule
        \textbf{Components}
        & \textbf{R@1}
        & \textbf{R@5}
        & \textbf{R@10}
        & \textbf{AP} \\
        \midrule

        \addlinespace[1pt]
        \rowcolor{black!8}
        \multicolumn{5}{@{}l}{\textit{(a) Geo-Contextual Evidence Bank}} \\ \midrule
        \addlinespace[1pt]

        \quad Baseline (VP Model)
        & 40.79
        & 67.55
        & 76.70
        & 52.91 \\

        \quad Only VLM CoT (GLM-4.6V)
        & 42.11
        & \textbf{69.02}
        & 77.90
        & 54.04 \\

        \quad Only VLM CoT (Qwen3-VL)
        & 41.84
        & 68.94
        & \underline{77.94}
        & 53.96 \\ \midrule

        \addlinespace[2pt]
        \rowcolor{black!8}
        \multicolumn{5}{@{}l}{\textit{(b) Uncertainty-Aware Agentic Reranking}} \\  \midrule
        \addlinespace[1pt]

        \quad Belief Decision
        & 42.07
        & \underline{68.97}
        & 77.93
        & 54.01 \\
        \quad $+$ Agentic Reranking
        & \underline{44.43}
        & 68.82
        & \textbf{77.98}
        & \underline{55.20} \\
        \quad $+$ Uncertainty Routing (Full)
        & \textbf{45.33}
        & 68.93
        & \textbf{77.98}
        & \textbf{55.79} \\

        \bottomrule
    \end{tabular}
    \caption{
        Ablation studies of the different main components of GEAR were evaluated on University-1652.
    }
    \label{tab3}
\end{table}

Table~\ref{tab3} reports ablations of GEAR on University-1652. Starting from the baseline, both VLM CoT branches improve accuracy through complementary geo-contextual evidence. GLM-4.6V raises R@1 from 40.79\% to 42.11\% and AP from 52.91\% to 54.04\%, while Qwen3-VL achieves comparable gains, confirming the effectiveness of VLM CoT cues. The \textit{belief decision} variant achieves 42.07\% R@1 and 54.01\% AP, indicating that multi-source evidential aggregation alone cannot resolve ambiguous top $k$ candidates. Proposing agentic reranking improves performance to 44.43\% R@1 and 55.20\% AP, but slightly reduces R@5 by perturbing reliable predictions. With \textit{uncertainty routing}, the full model reaches 45.33\% R@1 and 55.79\% AP, improving R@1 by 0.90 points and recovering 0.11 R@5 points, from 68.82\% to 68.93\%, while maintaining R@10 at 77.98\%. This confirms that SOT-Based uncertainty routing selectively applies corrective reasoning while preserving recall across the retrieved candidate pool.

\begin{figure}[h]
\centering
\includegraphics[width=0.995\linewidth]{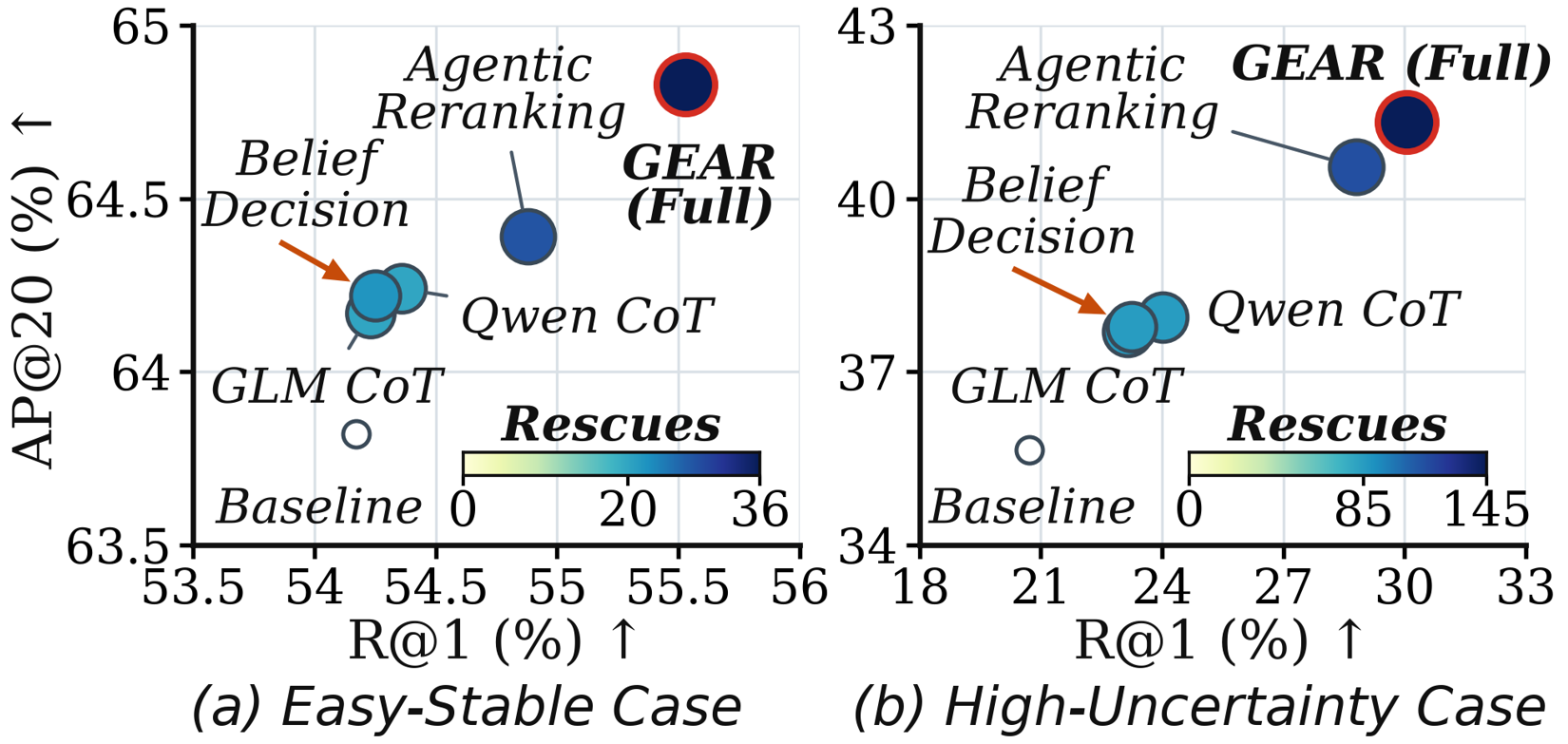}
\caption{Ablation results of different components on the \textit{Easy-Stable} and \textit{High-uncertainty} cases of University-1652.}
\label{fig:re}
\end{figure}

Figure~\ref{fig:re} further compares component-wise gains across the two cases. For \textit{Easy-Stable} samples, VLM CoT and Belief Decision yield modest gains, while GEAR further improves top-rank discrimination. Gains are more pronounced for \textit{High-Uncertainty} samples, where evidence verification and self-reflective decision substantially improve R@1 and AP@20 over VLM CoT variants. Across both subsets, GEAR achieves the strongest performance and recovers the most failed queries, validating uncertainty routing.

\begin{table}[t!]
    \centering
    \small
    \setlength{\tabcolsep}{7pt}
    \renewcommand{\arraystretch}{1.0}

    \begin{tabular}{@{}lccc@{}}
        \toprule
        \textbf{Components (w/o)}
        & \textbf{R@1}
        & \textbf{R@5}
        & \textbf{AP} \\
        \midrule

        \rowcolor{black!8}
        \multicolumn{4}{@{}l}{\textit{(a) SOT-based Uncertainty Routing}} \\ \midrule
        \quad Epistemic Uncertainty ($\alpha=0.0$)
        & 44.78
        & 68.75
        & 55.51 \\

        \quad Aleatoric Uncertainty ($\alpha=1.0$)
        & 42.23
        & 68.79
        & 54.09 \\

        \midrule
        \rowcolor{black!8}
        \multicolumn{4}{@{}l}{\textit{(b) Evidence-Guided Agentic Reranking}} \\ \midrule

        \quad Tree-Structured Challenger Proposal
        & 45.21
        & 68.76
        & 55.73 \\

        \quad Local Structural Consistency
        & 43.74
        & 68.79
        & 54.89 \\

        \quad Textual Semantic Consistency
        & 43.97
        & 68.67
        & 55.08 \\

        \bottomrule
    \end{tabular}

    \caption{
        Ablation of the two components in the Uncertainty-Aware Agentic Reranking module on University-1652. Each row removes the indicated component.
    }
    \label{tab:component_ablation}
\end{table}

\paragraph{Effect of SOT-Based Uncertainty Routing.}
Table~\ref{tab:component_ablation} evaluates the two uncertainty-routing components. Removing epistemic uncertainty ($\alpha=0$) decreases R@1 from 45.33\% to 44.78\%, indicating that source reliability and cross-source disagreement help detect insufficient evidence. Removing aleatoric uncertainty ($\alpha=1$) causes a larger drop to 42.23\% R@1 and 54.09\% AP, highlighting the importance of modeling ambiguity among visually similar candidates. Their combination therefore enables more reliable uncertainty estimation and routing.

\begin{figure}[t!]
\centering
\includegraphics[width=0.995\linewidth]{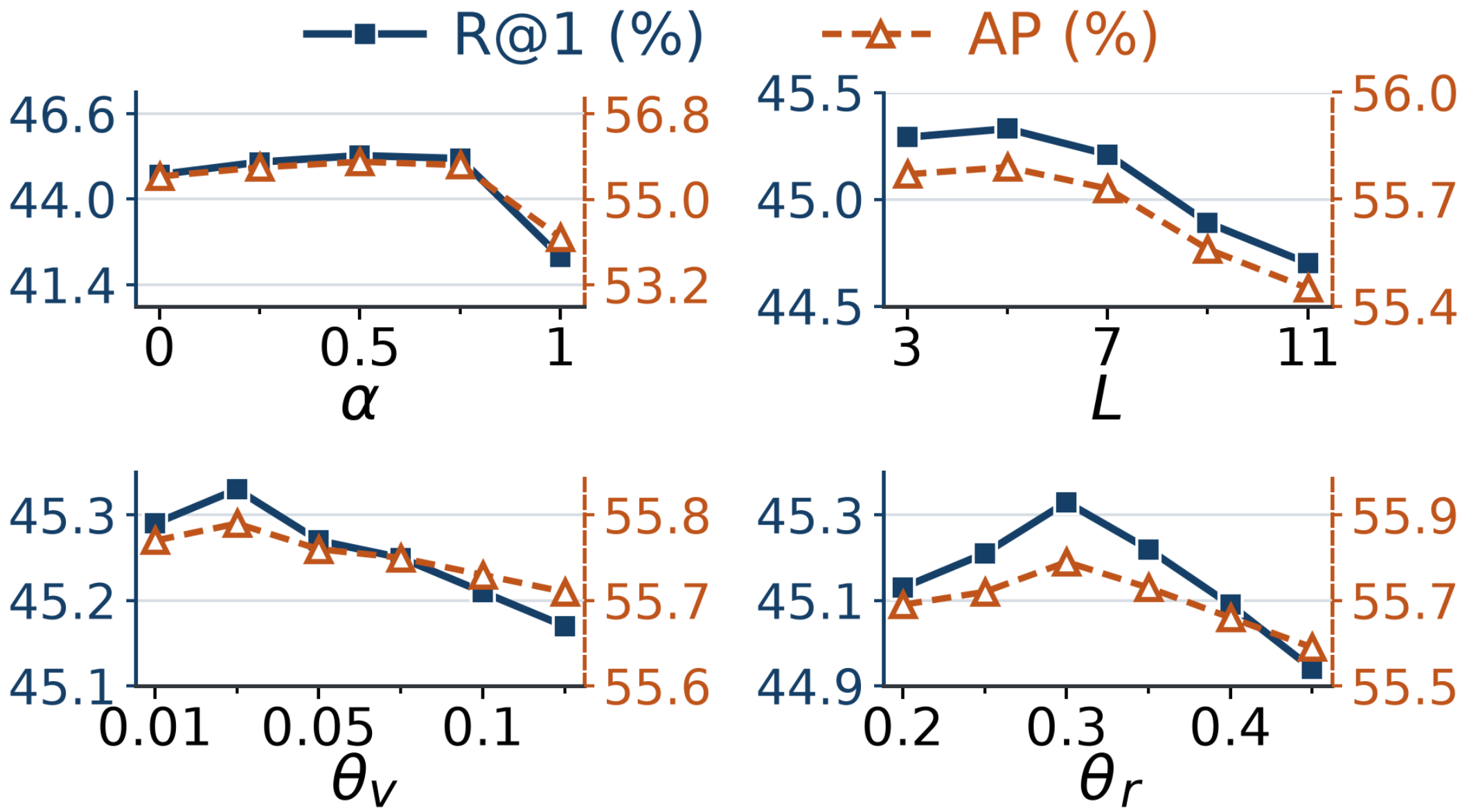}
\caption{Parameter sensitivity analysis of the Uncertainty-Aware Agentic Reranking module on University-1652.}
\label{fig:param}
\end{figure}

Figure~\ref{fig:param} further analyzes the routing threshold $\theta_r$ and balancing factor $\alpha$. GEAR performs best at $\theta_r=0.30$: smaller thresholds may unnecessarily route easy stable queries to agentic reranking, whereas larger thresholds overlook recoverable cases. As $\alpha$ increases from 0 to 0.5, both R@1 and AP improve, confirming their complementarity. Performance declines when either component dominates, with $\alpha=0.5$ providing the best balance.

\paragraph{Effect of Evidence-Guided Agentic Reranking.}
Table~\ref{tab:component_ablation} shows that removing the tree-structured challenger proposal reduces R@1 to 45.21\%, indicating that this efficient mechanism achieves gain by prioritizing competitive challengers. Meanwhile, removing local structural or textual semantic verification decreases R@1 to 43.74\% and 43.97\%, respectively, confirming the complementary roles of structural and geo-contextual evidence. Since R@5 remains nearly unchanged, the module primarily refines the ordering of visually confusable candidates within the retrieved pool with greater precision, rather than expanding candidate coverage.

To validate the parameter sensitivity, we performed experiments on challenger pool size $L$ and verification threshold $\theta_v$ in Figure~\ref{fig:param}. Setting $L=5$ achieves the best performance, indicating that a compact challenger pool preserves competitive alternatives while filtering weak distractors. Pairwise comparisons can further focus on informative candidates and provide finer-grained discrimination. The verification threshold $\theta_v$ achieves its best result at $0.025$, while overly permissive or restrictive settings may admit insufficiently supported challengers or suppress valid ranking corrections. GEAR remains stable within moderate parameter ranges.

\begin{figure}[t!]
\centering
\includegraphics[width=0.995\linewidth]{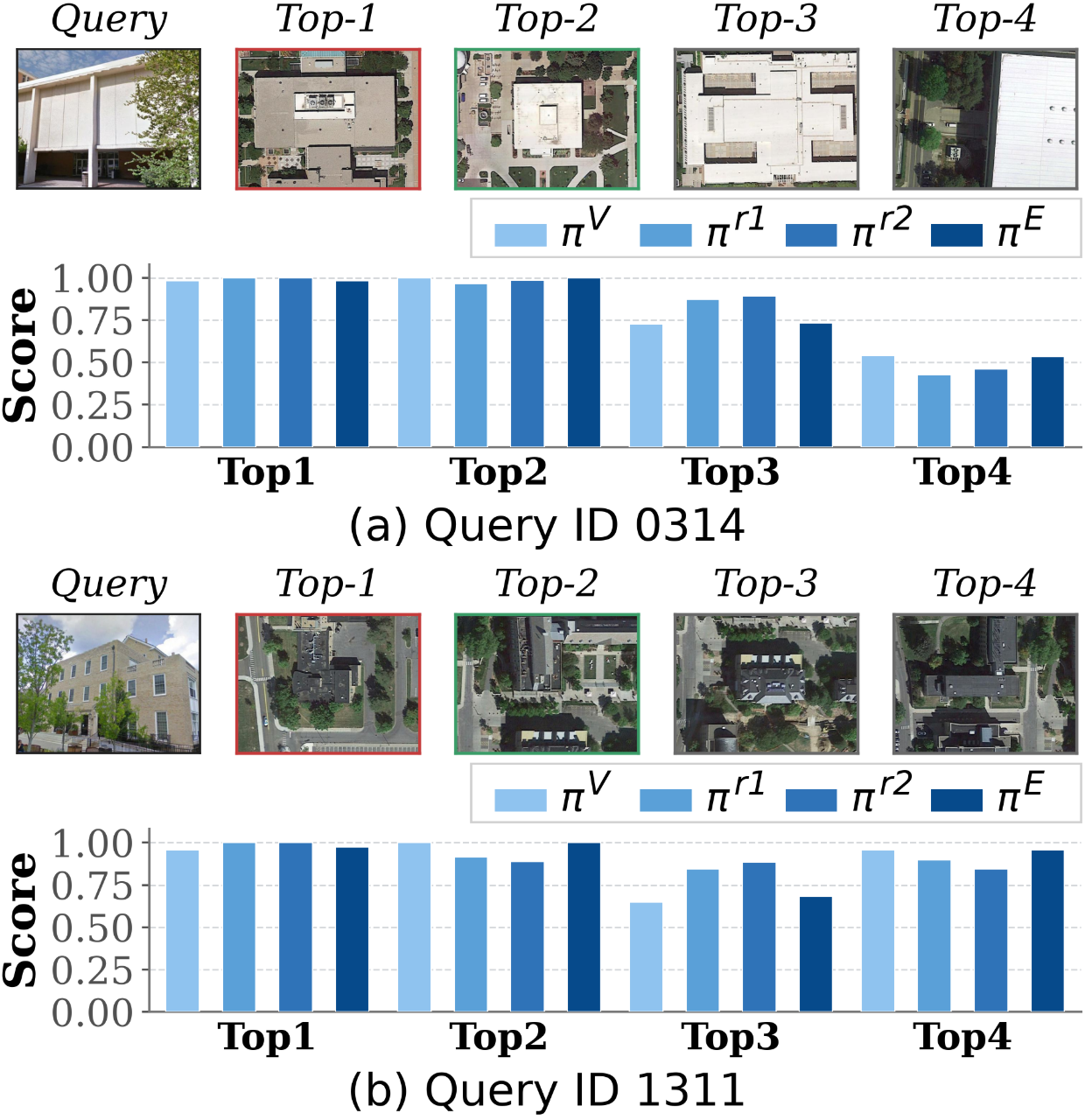}
\caption{Examples of Top 4 Ground$\to$Satellite matching results corrected by \textit{Belief Decision} over \textit{Majority Voting} on University-1652. Samples with red boxes denote the incorrect matches with majority voting, while green boxes are the correct predictions with belief scores.}
\label{fig:vs_re}
\end{figure}

\subsection{Qualitative Analysis}
We further provide qualitative analyses of the entropy-aware evidential aggregation module in University-1652. Figure~\ref{fig:vs_re} presents representative cases where \textit{Majority Voting} selects an incorrect Top 1 candidate, whereas \textit{Belief Decision} promotes the annotated Top 2 candidate. In both examples, the two VLM CoT sources favor the same incorrect candidate, forming a misleading consensus, while the VP model assigns stronger support to the ground-truth match. Majority voting considers only source-wise top hypotheses, ignoring confidence margins and source reliability. In contrast, entropy-aware evidential aggregation exploits complete score distributions and adaptively weights each source, producing a fused score $\pi^{E}$ that ranks the ground-truth candidate first. These results show that the resulting belief decision effectively mitigates correlated VLM errors and resolves conflicts between visual and reasoning evidence.

\begin{figure}[t!]
\centering
\includegraphics[width=0.98\linewidth]{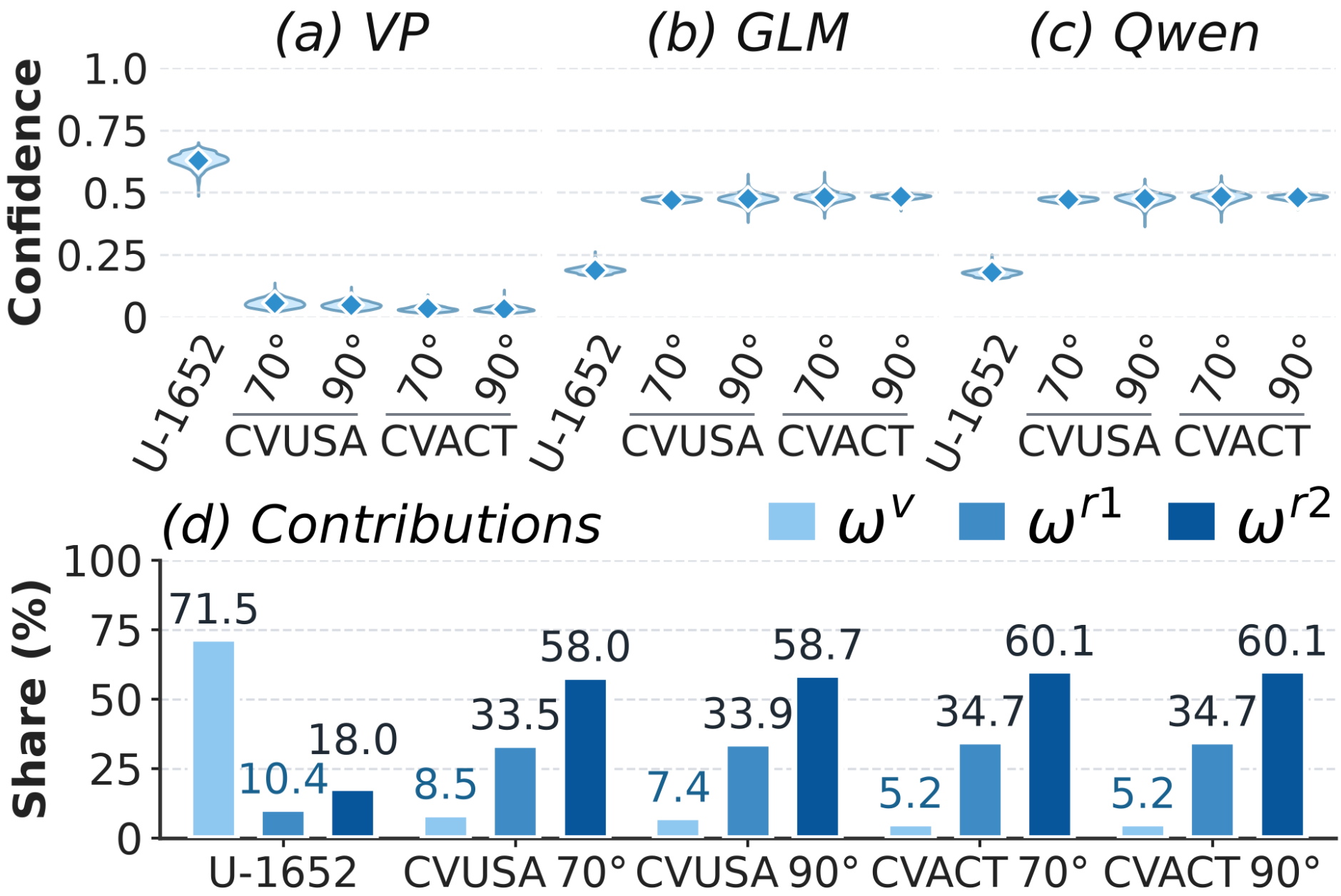}
\caption{(a), (b) and (c) are the confidence weights ($w^v$, $w^{r_1}$, $w^{r_2}$) of different sources; (d) the contributions on different datasets with various FoV settings.}
\label{fig:wt}
\end{figure}

Figure~\ref{fig:wt} further examines source reliability weights and effective contributions in University-1652. The VP model receives the highest weight and contributes 71.5\% of the fused evidence, compared with 10.4\% from $w^{r_1}$ and 18.0\% from $w^{r_2}$. On CVUSA and CVACT, its contribution decreases to 5.2-8.5\%, while $w^{r_2}$ dominates with 58.0-60.1\%, followed by $w^{r_1}$ with 33.5-34.7\%. Similar distributions across FoV settings indicate that GEAR maintains stable calibration while adapting fusion to dataset-specific source reliability.

\section{Conclusion}
We introduce GEAR, an uncertainty-aware agentic reranking framework for limited-FoV CVGL. Motivated by ground-truth matches often remaining among the retrieved top $k$ candidates, GEAR formulates CVGL as uncertainty-aware reranking. It integrates visual perception and CoT geo-contextual evidence into a unified belief, using SOT-based routing to characterize evidence insufficiency and candidate ambiguity. Easy-Stable queries are resolved through belief decision, while High-Uncertainty queries receive selective agentic reranking that verifies competing hypotheses using complementary structural and semantic evidence. Experiments on three benchmarks demonstrate consistent improvements in limited-FoV retrieval performance, supporting the effectiveness of GEAR and its potential as a model-agnostic and training-free approach to robust CVGL.

\section*{Acknowledgments}
This work was supported in part by Guangdong Science and Technology Department under Grant 2025A0505000062 and the “1+1+1 CUHK-CUHK(SZ)-GDSTC Joint Collaboration Fund - Grant 2025A0505000079”.

\clearpage
\appendix
\setcounter{secnumdepth}{2}
\setcounter{figure}{0}
\setcounter{table}{0}
\setcounter{algorithm}{0}
\setcounter{equation}{0}
\renewcommand{\thefigure}{S\arabic{figure}}
\renewcommand{\thetable}{S\arabic{table}}
\renewcommand{\thealgorithm}{S\arabic{algorithm}}
\renewcommand{\theequation}{S\arabic{equation}}
\section*{Supplementary Material}

\noindent\textbf{Appendix Outline.} This Appendix presents related work on limited-FoV cross-view geo-localization and multi-modal reasoning for geo-localization, additional methodological and implementation details, extended experimental analyses, qualitative results, and further discussion of the proposed Geo-Evidence Agentic Reranking (GEAR) framework. The contents are organized as follows:
\begin{itemize}
    \item \textbf{\S~\ref{supp:sec:related}: Related Work.}
    \item \textbf{\S~\ref{supp:sec:method_details}: More Details on Methodology.}
    \item \textbf{\S~\ref{supp:sec:extended_results}: Extended Experimental Results.}
    \item \textbf{\S~\ref{supp:sec:qualitative}: More Qualitative Results.}
    \item \textbf{\S~\ref{supp:sec:discussion}: Discussion.}
\end{itemize}

\section{Related Work}
\label{supp:sec:related}

\subsection{Limited-FoV Cross-View Geo-Localization}
Cross-view geo-localization (CVGL) retrieves the aerial or satellite image corresponding to a query captured from another viewpoint. Existing methods learn discriminative representations through global context modeling, spatial aggregation, geometric correspondence, 3D structural priors, or object-centric learning~\cite{r1,r2,r4,r5,r14,r33,r63,r64}. However, their performance remains sensitive to restricted and orientation-dependent query observations.

Related visual retrieval tasks also exploit semantic attributes to improve matching across camera views. AIVR-Net~\cite{zhang2024aivr} studies vehicle re-identification through joint learning of identity features and attribute-invariant representations, using identity-guided attention and domain alignment to support discriminative and generalizable matching. This work provides a related example of incorporating attribute-level information into visual retrieval; GEAR instead uses geo-contextual evidence for training-free reranking in limited-FoV cross-view geo-localization.

Limited-FoV methods improve robustness through specialized representation learning. ArcGeo combines an angular-margin objective with FoV-oriented augmentation~\cite{r57}, while ConGeo learns invariance across ground-view variations~\cite{r7}. PLGeo models patch-level correspondence under orientation discrepancies~\cite{r8}, and HCL-Geo progressively adapts to restricted FoVs through continual learning~\cite{r9}. These methods rely primarily on task-specific representation learning, whereas GEAR retains the visual perception model and addresses candidate discrimination through training-free, uncertainty-aware reranking.

\subsection{Multi-modal Reasoning for Geo-Localization}
Vision-Language Models (VLMs) enable cross-modal scene understanding, instruction-conditioned inference, and multi-step visual reasoning beyond global appearance matching~\cite{r10,r12,r15}. Beyond language-based reasoning, recent remote-sensing work also demonstrates the effects of cross-modal geographic context, such as structured OpenStreetMap information which provide more evidence~\cite{r70}. For geo-localization, GeoReasoner reasons over discriminative street-view cues~\cite{r59}, Img2Loc combines multi-modal foundation models with retrieval-augmented generation~\cite{r60}, and G3 jointly models images, coordinates, and textual descriptions for retrieval and verification~\cite{r58}. Although targeting conventional image geo-localization, these studies demonstrate the complementary value of multi-modal geographic evidence.

In ground-to-satellite matching, Street2Orbit leverages location semantics and LLM guidance without task-specific training~\cite{r38}, while VICI employs VLM reasoning to rerank limited-FoV street-to-satellite candidates~\cite{r67}. However, VLM reasoning is computationally prohibitive for large-scale gallery and susceptible to superficial semantic agreement and unsupported visual cues~\cite{r16}, particularly when limited-FoV observations provide incomplete cross-view evidence. Addressing these limitations requires computationally selective and evidence-grounded reasoning. We therefore introduce agentic reranking into limited-FoV CVGL. GEAR generates query-level CoT evidence once and confines candidate-level VLM rerank scores and pairwise comparison to the Top-$k$ candidates. Uncertainty Routing selectively triggers additional agentic verification, while ranking revisions are permitted only when the challenger receives stronger evidence support and reduces predictive uncertainty.

\section{More Details on Methodology}
\label{supp:sec:method_details}

\begin{table*}[t]
\centering
\small
\setlength{\tabcolsep}{8pt}
\begin{tabular}{@{}lcccc@{}}
\toprule
Dataset
& \shortstack{VP Ground Input}
& \shortstack{VP Satellite Input}
& \shortstack{VLM CoT Ground Input}
& \shortstack{VLM CoT Satellite Input} \\
\midrule
University-1652
& $448 \times 448$
& $448 \times 448$
& $512 \times 512$ (dynamic)
& $512 \times 512$ (dynamic) \\

CVUSA ($\mathrm{FoV}=70^\circ$)
& $140 \times 768$
& $384 \times 384$
& $140 \times 768$ (dynamic)
& $512 \times 512$ (dynamic) \\

CVUSA ($\mathrm{FoV}=90^\circ$)
& $140 \times 768$
& $384 \times 384$
& $140 \times 768$ (dynamic)
& $512 \times 512$ (dynamic) \\

CVACT-Val ($\mathrm{FoV}=70^\circ$)
& $140 \times 768$
& $384 \times 384$
& $140 \times 768$ (dynamic)
& $512 \times 512$ (dynamic) \\

CVACT-Val ($\mathrm{FoV}=90^\circ$)
& $140 \times 768$
& $384 \times 384$
& $140 \times 768$ (dynamic)
& $512 \times 512$ (dynamic) \\
\bottomrule
\end{tabular}
\caption{VP model and VLM CoT input resolutions across datasets and FoV settings. Both VLM CoT branches employ aspect-ratio-preserving, patch-aligned dynamic resizing. The reported resolutions denote the prepared input sizes, while ``dynamic'' indicates that the VLM processor adaptively adjusts them to satisfy visual-token constraints without distorting the original aspect ratio.}
\label{supp:tab:input_resolutions}
\end{table*}

\subsection{More Implementation Details}
Unlike previous VLM-based frameworks that rely on task-specific adaptation or fine-tuning~\cite{r69}, GEAR adopts a training-free reranking framework, which means that the VP model, CoT VLMs, and VLM reranker remain frozen without additional training optimization. The visual backbones follow standard dataset-specific pretraining or fine-tuning protocols under existing CVGL evaluation settings.

The implementation settings for University-1652 are detailed in the main paper. For CVUSA and CVACT, we use HCL-Geo models pretrained separately on their respective datasets. Table~\ref{supp:tab:input_resolutions} summarizes the original image resolutions and corresponding VP inputs across datasets and FoV settings. The candidate set size $k$ and balancing factor $\alpha$ are fixed at $20$ and $0.5$, respectively. For both CVUSA and CVACT, we set $\theta_r=0.35$ and $\theta_{\max}=0.50$, with $\theta_v=0.015$ for CVUSA and $0.010$ for CVACT. And the same hyperparameters were shared across the two FoV settings of each dataset.

\subsection{The proposed GEAR Reranking Procedure}
Algorithm~\ref{supp:alg:gear} summarizes the overall inference pipeline of GEAR. The VP model first retrieves the Top-$k$ candidates, from which visual scores, VLM CoT cues, and multi-modal reranking scores are organized into the Geo-Contextual Evidence Bank. GEAR then performs entropy-aware evidence aggregation and derives belief scores and predictive uncertainty through Subjective Opinion Theory. Easy-Stable queries are directly reranked by their belief scores, whereas High-Uncertainty queries undergo Evidence-Guided Agentic Reranking. For the latter, a challenger is selected through tree-structured pairwise comparison and verified using complementary structural and semantic evidence. The affected candidate subset is revised only when the challenger receives sufficient verification support and reduces uncertainty.

\begin{algorithm}[t]
\caption{The overall reranking pipeline of GEAR}
\label{supp:alg:gear}
\begin{algorithmic}[1]
\REQUIRE Query image $I_{q_i}$; gallery $\mathcal{G}$; VP model; CoT VLMs; VLM Reranker; Hyper-parameters ($k$, $\alpha$, $L$, $\theta_r$, $\theta_{\max}$, and $\theta_v$),
\ENSURE Final candidate ranking $\mathbf{r}_i^{+}$
\STATE Retrieve the Top-$k$ candidate set $\mathcal{C}_i$ with the VP model.
\STATE Generate complementary CoT cues through CoT VLMs and compute VLM rerank scores by VLM Reranker.
\STATE Construct the Geo-Contextual Evidence Bank $\mathcal{M}_i$.
\STATE Fuse $\boldsymbol{\pi}_i^{v}$, $\boldsymbol{\pi}_i^{r_1}$ and $\boldsymbol{\pi}_i^{r_2}$ through an Entropy-based Evidence Aggregation to obtain $\boldsymbol{\pi}_i^{E}$.
\STATE Compute Belief Score $\mathbf{b}_i$ through Subjective Opinion Theory.
\STATE Sort $\mathcal{C}_i$ according to $\mathbf{b}_i$ to obtain the initial ranking $\mathbf{r}_i$.
\STATE Initialize $\mathbf r_i^+$ $\leftarrow$ $\mathbf r_i$.
\STATE Compute $U_i^{\mathrm{epi}}$, $U_i^{\mathrm{ale}}$, and $\delta_i$.
\IF{$\delta_i < \theta_r$ and
$\max(U_i^{\mathrm{epi}},U_i^{\mathrm{ale}})<\theta_{\max}$}
    \STATE Rerank $\mathcal C_i$ based on $\mathbf b_i$ to obtain the initial ranking $\mathbf r_i$.
\ELSE
    \STATE Set the top-ranked candidate in $r_i$ as the initial hypothesis $h_i$.
    \STATE Construct a challenger pool with size $L$.
    \STATE Select challenger $\tilde{h}_i$ through tree-structured pairwise comparison.
    \STATE Verify $h_i$ and $\tilde{h}_i$ using local structural and textual semantic evidence.
    \IF{$\Delta\mathcal{V}_i\geq\theta_v$ and $\delta_i^{+}<\delta_i$}
        \STATE Promote $\tilde{h}_i$ and update the affected candidate subset as the ranking $\mathbf{r_i^+}$.
    \ELSE
        \STATE Preserve the initial ranking $\mathbf{r}_i$.
    \ENDIF
\ENDIF
\STATE \textbf{return} The final reranked candidates $\mathbf r_i^{+}$.
\end{algorithmic}
\end{algorithm}

\subsection{Details on Geo-Contextual Evidence Bank Construction}
\begin{figure*}[htbp]
\centering
\includegraphics[width=0.98\linewidth]{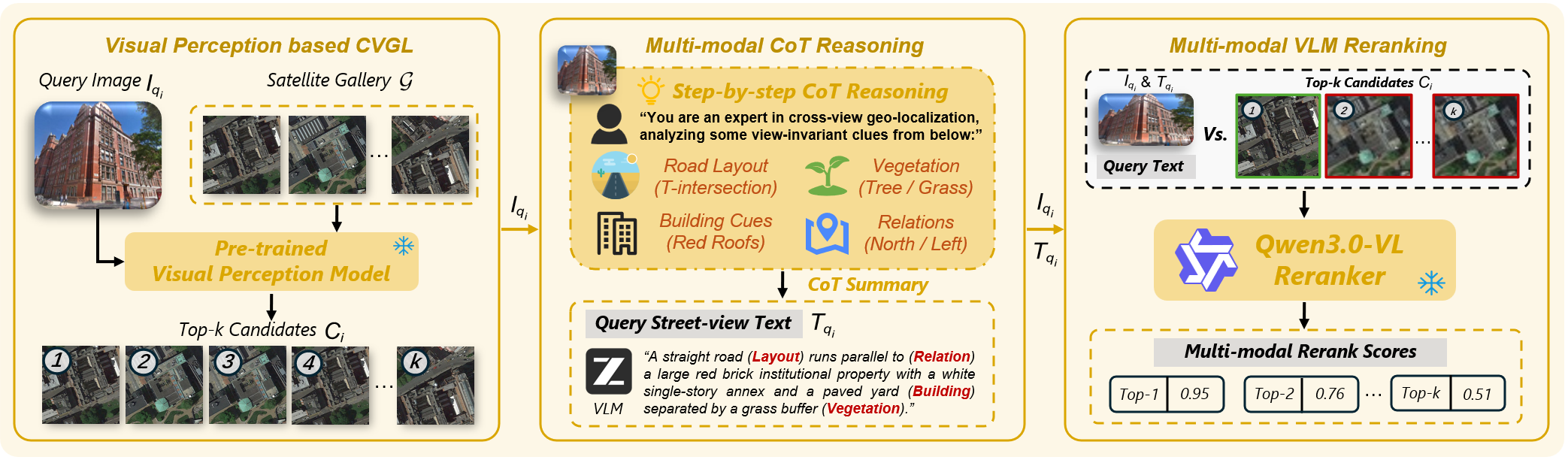}
\caption{Overall construction pipeline of Geo-Contextual Evidence Bank. The visual perception based CVGL module first computes visual perception scores and retrieves the Top-$k$ satellite candidates. The Multi-modal CoT Reasoning module then employs a VLM to perform step-by-step analysis of the query image from four geo-contextual aspects and summarizes the observations into CoT evidence cues. Finally, the VLM reranker separately evaluates image-conditioned and CoT-conditioned compatibility and combines the resulting scores through agreement-aware fusion to obtain multimodal reranking scores.}
\label{supp:fig:cot}
\end{figure*}

We illustrate the detailed design of Multi-modal CoT Reasoning in Figure~\ref{supp:fig:cot}. Given a query image $I_{q_i}$ and satellite gallery $\mathcal{G}$, the VP model first computes cross-view similarity scores and retrieves the Top-$k$ candidates $\mathcal{C}_i$. The VLM then performs step-by-step reasoning over the query image from four geo-contextual aspects, including road layout, vegetation, building cues, and relative spatial relations, and summarizes the resulting observations into a compact CoT evidence cue $T_{q_i}$. Finally, the query image, CoT evidence cue, and each retrieved satellite candidate are jointly processed by the multimodal VLM reranker to estimate candidate-level reranking scores. These scores provide complementary semantic evidence for subsequent evidential aggregation and uncertainty-aware agentic reranking.

For each satellite candidate $I_{g_j}$, the VLM reranker estimates two complementary matching scores. The image-conditioned score measures the direct visual correspondence between the limited-FoV query $I_{q_i}$ and $I_{g_j}$, whereas the VLM CoT rerank score evaluates the semantic consistency between the $i$-th query-level CoT cue $T_{q_i}^{(r_n)}$ from $r_n$-th VLM and the candidates:
\begin{equation}
\small
p_{ij}^{I}
=
P_{\mathrm{vr}}
\left(
\mathrm{Yes}\mid I_{q_i},I_{g_j}
\right),
\,
p_{ij}^{T,(r_n)}
=
P_{\mathrm{vr}}
\left(
\mathrm{Yes}\mid T_{q_i}^{(r_n)},I_{g_j}
\right),
\label{supp:eq:image_text_scores}
\end{equation}
where $p_{ij}^{I}$ and $p_{ij}^{T,(r_n)}$ denote the image-conditioned and CoT-conditioned matching scores, respectively.

To mitigate incomplete or noisy CoT evidence, an agreement coefficient is computed by comparing the CoT-conditioned score with both the image-conditioned score and the normalized visual retrieval score $\hat{s}_{ij}^{V}$:
\begin{equation}
\small
g_{ij}^{(r_n)}
=
\left[
1-\frac{1}{2}
\left(
\left|p_{ij}^{T,(r_n)}-p_{ij}^{I}\right|
+
\left|p_{ij}^{T,(r_n)}-\hat{s}_{ij}^{V}\right|
\right)
\right]_{+},
\label{supp:eq:agreement_coefficient}
\end{equation}
where $[\cdot]_{+}=\max(0, \cdot)$ ensures non-negativity, and a larger $g_{ij}^{(r_n)}$ indicates stronger agreement between the CoT evidence and the complementary visual predictions.

The final multimodal matching score adaptively combines the visual and textual evidence according to the following agreement mechanism:
\begin{equation}
\small
p_{ij}^{(r_n)}
=
\frac{p_{ij}^{I}
+
\left(g_{ij}^{(r_n)}\right)^{\gamma}
p_{ij}^{T,(r_n)}
}{
1
+
\left(g_{ij}^{(r_n)}\right)^{\gamma}
},
\label{supp:eq:agreement_aware_cot_reranking}
\end{equation}
where $\gamma$ determines the sensitivity to evidence agreement ($\gamma$ is 0.5). Equation~(2) in the main paper uses $P_{\mathrm{vr}}$ as compact notation for this complete agreement-aware scoring procedure. The final score stored in the Geo-Contextual Evidence Bank is $p_{ij}^{(r_n)}$, as defined in Eq.~(S3).

Finally, the VLM reranker separately estimates image-conditioned compatibility from each query--candidate image pair and CoT-conditioned compatibility from each cue--candidate pair. Their agreement with the normalized VP score produces the final multimodal reranking score through Eqs.~(S2)-(S3).

\subsection{Details on Evidence-Guided Agentic Reranking}
\paragraph{Evidence Verification.}
The challenger proposal identifies a competitive alternative, but does not determine whether it is better supported than the initial hypothesis. The agent therefore retrieves candidate-level evidence for $h_i$ and $\tilde{h}_i$ from the Geo-Contextual Evidence Bank $\mathcal{M}_i$ and evaluates both hypotheses through complementary local structural and textual semantic verification.

\paragraph{Local Structural Consistency.}
For each hypothesis $h\in\{h_i,\tilde{h}_i\}$, we construct fixed asymmetric region pyramids for the query image $I_{q_i}$ and candidate satellite image $I_{g_h}$. Each region is specified by normalized coordinates $(x_{\min},y_{\min},x_{\max},y_{\max})$:
\begin{equation}
\small
\begin{aligned}
\mathcal{R}_{q_i}=\{&
(0,0,1,1),\,
(0.12,0,0.88,1),\,
(0,0,0.68,1),\\
&
(0.32,0,1,1),\,
(0,0.18,1,1)
\},\\[2pt]
\mathcal{R}_{g_h}=\{&
(0,0,1,1),\,
(0.14,0.14,0.86,0.86),\\
&
(0,0,0.66,0.66),\,
(0.34,0,1,0.66),\\
&
(0,0.34,0.66,1),\,
(0.34,0.34,1,1)
\}.
\end{aligned}
\label{supp:eq:local_region_coordinates}
\end{equation}

This construction yields $A=5$ ground-view regions and $B=6$ satellite-view regions. The asymmetric layouts preserve horizontally distributed facade and road cues in the ground view while capturing central and quadrant-level structures in the satellite view.

We project and $\ell_2$-normalize the output visual representation to obtain $\mathbf{z}_{q_i}^{a}$ and $\mathbf{z}_{g_h}^{b}$. Their local cross-view correspondence is computed as:
\begin{equation}
\small
s_{ab}(h)
=
\left\langle
\mathbf{z}_{q_i}^{a},
\mathbf{z}_{g_h}^{b}
\right\rangle,
\qquad
a=1,\ldots,A,\quad b=1,\ldots,B.
\label{supp:eq:local_correspondence}
\end{equation}

The resulting correspondence matrix
$\mathbf{S}_i(h)=[s_{ab}(h)]\in\mathbb{R}^{5\times6}$
contains cosine similarities between all cross-view region pairs. The region coordinates remain fixed across samples and require no additional spatial annotations.

To jointly account for discriminative local matches and their regional corroboration, $\mathbf{S}_i(h)=[s_{ab}(h)]_{a,b}$ denotes the local correspondence matrix. We define the Local Structural Consistency score as below:
\begin{equation}
\small
\mathrm{Loc}_i(h)
=
\eta\max\!\bigl(\mathbf{S}_i(h)\bigr)
+
(1-\eta)\,
\operatorname{AvgTop}_{K_{\mathrm{loc}}}
\!\bigl(\mathbf{S}_i(h)\bigr),
\label{supp:eq:local_consistency}
\end{equation}
where $\operatorname{AvgTop}_{K_{\mathrm{loc}}}(\cdot)$ denotes the average of the $K_{\mathrm{loc}}$ highest correspondence scores ($K_{\mathrm{loc}}=$ 8), and $\eta$ balances the two terms ($\eta$ is set to 0.35). The maximum correspondence captures highly discriminative local evidence, whereas the Top-$K_{\mathrm{loc}}$ average measures whether this evidence is supported by multiple region pairs. Accordingly, $\mathrm{Loc}_i(h)$ favors hypotheses with view-consistent local geometry rather than isolated patch-level similarity.

\paragraph{Textual Semantic Consistency.}
Textual semantic verification directly reuses multi-modal CoT evidence $\{T_{q_i}^{(r_n)}\}_{n=1}^{N}$ and associated candidate-level reranking scores $\{p_{ih}^{(r_n)}\}_{n=1}^{N}$ stored in $\mathcal{M}_i$. Since each $p_{ih}^{(r_n)}$ is obtained by agreement-aware fusion of image-conditioned and CoT-conditioned compatibility, it quantifies candidate-specific semantic compatibility rather than relying on an independently generated textual description. We derive the reliability of each VLM CoT source from the entropy-aware weights in Eq.~(5):
\begin{equation}
\small
\omega_i^{(r_n)}
=
\frac{w_i^{r_n}}
{\sum_{m=1}^{N}w_i^{r_m}},
\,
\sum_{n=1}^{N}\omega_i^{(r_n)}=1.
\label{supp:eq:semantic_reliability}
\end{equation}

The Textual Semantic Consistency score is then obtained by reliability-weighted aggregation:
\begin{equation}
\small
\mathrm{Sem}_i(h)
=
\sum_{n=1}^{N}
\omega_i^{(r_n)}
p_{ih}^{(r_n)}.
\label{supp:eq:semantic_consistency}
\end{equation}

This score favors hypotheses consistently supported by geo-contextual evidence across complementary reasoning sources, including scene function, inferred overhead layout, road topology, and relative spatial relations.

\paragraph{Consistency Verification Aggregation.}
To place the heterogeneous verification signals on a comparable scale, we normalize the local structural and textual semantic scores over the competing hypothesis set
$\mathcal P_i=\{h_i,\tilde h_i\}$:
\begin{equation}
\small
\ell_i(h)
=
\operatorname{Norm}_{\mathcal{P}_i}
\left(\mathrm{Loc}_i(h)\right),
\,
s_i(h)
=
\operatorname{Norm}_{\mathcal{P}_i}
\left(\mathrm{Sem}_i(h)\right),
\label{supp:eq:verification_normalization}
\end{equation}
where $\ell_i(h)$ and $s_i(h)$ denote the structural and semantic verification scores through Min-Max normalization, respectively.

The overall verification support is obtained by equally aggregating the two complementary signals:
\begin{equation}
\small
\mathcal{V}_i(h)
=
\frac{1}{2}
\left(
\ell_i(h)+s_i(h)
\right),
\label{supp:eq:verification_aggregation}
\end{equation}
where $\mathcal{V}_i(h)$ denotes the aggregated verification support for hypothesis $h\in\mathcal{P}_i$.

\paragraph{Posterior Uncertainty Update.}
The verification operation in Eq.~(19) of the main paper updates only the fused candidate distribution $\boldsymbol{\pi}_i^{+}$, rather than the individual source distributions. Consequently, the source-derived epistemic uncertainty remains unchanged:
\begin{equation}
\small
U_i^{\mathrm{epi},+}
=
U_i^{\mathrm{epi}}.
\label{supp:eq:posterior_epistemic}
\end{equation}

The posterior aleatoric uncertainty is recomputed from the updated candidate distribution:
\begin{equation}
\small
U_i^{\mathrm{ale},+}
=
\frac{k}{k-1}
\left(
1-
\sum_{j=1}^{k}
\left(\pi_{ij}^{+}\right)^2
\right).
\label{supp:eq:posterior_aleatoric}
\end{equation}

The posterior routing score is therefore defined as
\begin{equation}
\small
\delta_i^{+}
=
\alpha U_i^{\mathrm{epi}}
+
(1-\alpha)U_i^{\mathrm{ale},+}.
\label{supp:eq:posterior_routing}
\end{equation}

A challenger is accepted only when it satisfies both the verification-support condition and $\delta_i^{+}<\delta_i$.

\subsection{Prompt Templates}
\label{supp:sec:prompts}
The following prompt templates are used in GEAR for Multi-modal CoT Reasoning, Multi-modal VLM Reranking, and Tree-Structured Challenger Proposal, respectively.

\noindent\textbf{(1) Multi-modal CoT Reasoning Prompt.}

\vspace{1mm}
\promptblock{System Prompt}{%
You are an expert analyst for cross-view geo-localization. Given a
limited-FoV street-view query image, produce a retrieval-oriented
description for matching satellite-view candidates. Focus on stable
and viewpoint-invariant geographic cues, including scene function,
road topology, building arrangement, open areas, vegetation, and
large-scale land-use patterns. Do not rely on color, illumination,
weather, shadows, transient objects, or unsupported directional cues.
When the visible evidence is incomplete or ambiguous, explicitly state
the uncertainty. Return valid JSON only.}

\vspace{1.5mm}
\promptblock{User Prompt}{%
Analyze the given limited-FoV query image for street-to-satellite
retrieval. First identify its functional semantics and stable semantic
anchors. Then infer the supported satellite-view semantics and
overhead layout. Describe the road topology and relative spatial
relations among buildings, open areas, and vegetation. Finally,
separate reliable evidence from ambiguous or missing cues caused by
the limited field of view. Return structured semantic analysis,
overhead-view hypothesis, spatial analysis, uncertainty analysis, and
a concise retrieval-oriented geo-contextual cue.}

\vspace{2mm}
\noindent\textbf{(2) CoT-based Visual Reranking Prompt.}
\vspace{2mm}

\vspace{1mm}
\promptblock{System Prompt}{%
You are a cross-view geo-localization verifier. Assess whether a
limited-FoV ground-view query and a satellite candidate depict the same
location. Base the judgment on stable cross-view evidence rather than
appearance-sensitive details.}

\vspace{1.5mm}
\promptblock{User Prompt}{%
\textbf{Query image:} <QUERY\_IMAGE>

\textbf{Candidate satellite image:} <CANDIDATE\_IMAGE>

Determine whether the candidate satellite image depicts the same
location as the query image. Consider road topology, building
arrangement, open areas, and relative spatial relations. Return only
``Yes'' or ``No''.}

\vspace{2mm}
\noindent\textbf{(3) CoT-based Textual Reranking Prompt.}
\vspace{2mm}

\vspace{1mm}
\promptblock{System Prompt}{%
You are a cross-view geo-localization verifier. Evaluate whether a
retrieval-oriented geo-contextual cue is compatible with a satellite
candidate. Treat the cue as auxiliary semantic evidence and remain
conservative when it is incomplete or ambiguous.}

\vspace{1.5mm}
\promptblock{User Prompt}{%
\textbf{Geo-contextual cue:} <COT\_CUE>

\textbf{Candidate satellite image:} <CANDIDATE\_IMAGE>

Determine whether the satellite image is compatible with the described
scene function, overhead-view hypothesis, road topology, and spatial
layout. Return only ``Yes'' or ``No''.}

\vspace{2mm}
\noindent\textbf{(4) Tree-Structured Challenger Proposal Prompt.}
\vspace{2mm}

\vspace{1mm}
\promptblock{System Prompt}{%
You are a cross-view geo-localization adjudicator. Compare two
satellite candidates for a limited-FoV query and select the candidate
with stronger cross-view consistency. Prioritize stable geometric and
spatial evidence over color, illumination, shadows, and transient
objects.}

\vspace{1.5mm}
\promptblock{User Prompt}{%
\textbf{Query image:} <QUERY\_IMAGE>

\textbf{Candidate A:} <CANDIDATE\_A>

\textbf{Candidate B:} <CANDIDATE\_B>

Compare Candidates A and B using road topology, building arrangement,
open-area boundaries, and relative spatial relations. Select the
candidate that better matches the query image. Return
\texttt{\{"choice": ``A'' | ``B'', ``reason": ``...''\}}.}

\section{Extended Experimental Results}
\label{supp:sec:extended_results}

\subsection{Dataset Statistics}
\label{supp:sec:supp_dataset_statistics}
Table~\ref{supp:tab:supp_dataset_statistics} summarizes the view-specific image distributions under the ground-to-satellite retrieval protocol. CVUSA~\cite{r39} and CVACT-Val~\cite{r40} provide one ground-view panorama and one satellite image per sample. University-1652~\cite{r41} contains multiple ground-view images per location; for evaluation, we use its 2,579 street-view queries and 951 satellite-view gallery images.

\begin{table*}[t]
\centering
\small
\setlength{\tabcolsep}{6pt}
\renewcommand{\arraystretch}{1.12}
\begin{tabular}{@{}lcccc@{}}
\toprule
\textbf{Dataset} & \textbf{Split} & \textbf{Location IDs (G/S)} & \textbf{Ground View} & \textbf{Satellite View} \\
\midrule
\multirow{2}{*}{University-1652} & Train & 701 / 701 & 11,663 & 701 \\
& Test & 701 / 951 & 2,579 & 951 \\
\midrule
\multirow{2}{*}{CVUSA} & Train & 35,532 / 35,532 & 35,532 & 35,532 \\
& Test & 8,884 / 8,884 & 8,884 & 8,884 \\
\midrule
\multirow{2}{*}{CVACT} & Train & 35,532 / 35,532 & 35,532 & 35,532 \\
& Val & 8,884 / 8,884 & 8,884 & 8,884 \\
\bottomrule
\end{tabular}
\caption{View-specific image distributions for the ground-to-satellite retrieval protocol. G/S denotes ground-query and satellite-gallery location IDs. University-1652 test counts correspond to street-view queries and satellite-view gallery images; CVACT-Val denotes the standard validation split used for evaluation.}
\label{supp:tab:supp_dataset_statistics}
\end{table*}

These distributions characterize complementary evaluation settings. CVUSA and CVACT-Val provide balanced one-to-one ground-satellite pairs, enabling controlled comparisons under FoV cropping. By contrast, University-1652 comprises 2,579 street-view queries from 701 locations and a gallery of 951 satellite identities, providing multiple query observations per location and additional gallery distractors. Collectively, the three benchmarks assess robustness to restricted visual observations and fine-grained candidate discrimination across varying retrieval scales.

\subsection{Comparison with Different VLM Agents}
To assess the compatibility of GEAR with different compact VLM agents, we compare Qwen3-VL-Reranker-2B~\cite{r25} with three lightweight open-source VLMs with fewer than 3B parameters: InternVL3.5-2B~\cite{r65}, Qwen3-VL-2B-Instruct~\cite{r26}, and MiniCPM-V-4.6~\cite{r66}. Restricting the comparison to compact models enables efficient VLM-agent inference and practical deployment. All agents use identical candidate sets, prompts, uncertainty-routing thresholds, and verification settings, thereby isolating the effect of the underlying VLM on reranking performance.

\begin{table}[t!]
\centering
\small
\setlength{\tabcolsep}{5.5pt}
\renewcommand{\arraystretch}{1.1}
\begin{tabular}{lccc}
\toprule
\textbf{VLM Agent} & \textbf{R@1} & \textbf{R@5} & \textbf{AP} \\
\midrule
Qwen3-VL-2B-Instruct & 44.32 & 68.67 & 55.22 \\
InternVL3.5-2B & 43.43 & 68.67 & 54.69 \\
MiniCPM-V-4.6 & 43.66 & 68.63 & 54.85 \\
\midrule
Qwen3-VL-Reranker-2B & \textbf{45.33} & \textbf{68.93} & \textbf{55.79} \\
\bottomrule
\end{tabular}
\caption{Performance ($\%$) Comparison of compact VLM agents for GEAR on University-1652.}
\label{supp:tab:vlm_agents}
\end{table}

Table~\ref{supp:tab:vlm_agents} shows that GEAR maintains competitive performance with all compact VLM agents, indicating that the proposed routing and verification design remains effective across the tested family of compact VLM backbones. Qwen3-VL-Reranker-2B achieves the best performance, surpassing the strongest general-purpose alternative, Qwen3-VL-2B-Instruct, by 1.01 points in R@1 and 0.57 points in AP. In contrast, the three general VLMs obtain highly similar R@5 values (68.63-68.67), suggesting that the agent choice primarily affects fine-grained Top-1 discrimination rather than candidate recall. The specialized multimodal reranker therefore provides more effective pairwise evidence assessment, while the results with alternative agents demonstrate the practical extensibility of GEAR.

\subsection{More Ablations on GEAR}
We further conduct extended ablation studies to evaluate the contributions of multi-modal VLM reranking, evidential aggregation, agentic reranking, and uncertainty routing in Table~\ref{supp:tab:vlm_reranking_ablation}. To isolate the contribution of GEAR from the retrieval backbone, all variants use the same frozen VP checkpoint and identical Top-$k$ candidate sets. Under this controlled setting, the full GEAR improves R@1 from 40.79\% to 45.33\% and AP from 52.91\% to 55.79\% on University-1652. Comparisons with previously published methods contextualize the overall system performance rather than attributing the entire performance gap to reranking.

\paragraph{Geo-Contextual Evidence Bank.}
The visual-only VLM reranker consistently improves R@1 over the VP baseline and generally improves the remaining retrieval metrics, while incorporating GLM or Qwen CoT evidence generally provides further gains across datasets and FoV settings. These results demonstrate that query-level CoT cues provide complementary geo-contextual evidence beyond direct image-conditioned reranking.

\paragraph{Evidence Aggregation.}
Among the evidence aggregation strategies, Belief Decision generally outperforms Majority Voting and Equal-Weight Fusion. For example, it achieves 42.07\% R@1 on University-1652, compared with 40.95\% and 41.33\%, respectively. Similar improvements are observed across CVUSA and CVACT-Val, demonstrating the advantage of reliability-aware aggregation over discrete consensus or uniform source weighting.

\paragraph{Uncertainty-Aware Agentic Reranking.}
Agentic Reranking further improves candidate discrimination, with pronounced gains on University-1652 and CVACT-Val. Uncertainty Routing consistently increases R@1 over ungated agentic reranking across all settings, enabling the full model to achieve the highest R@1 in all five evaluation scenarios. Specifically, on University-1652, Agentic Reranking raises R@1 from 42.07\% to 44.43\% and AP from 54.01\% to 55.20\%, while Uncertainty Routing further improves them to 45.33\% and 55.79\%, respectively. This result confirms that uncertainty-aware selection effectively allocates additional verification to ambiguous queries while preserving reliable predictions.

The tree-structured challenger proposal primarily improves comparison efficiency rather than serving as the dominant source of accuracy gains. With $L=5$, it reduces the number of challenger comparisons from 10 exhaustive pairs to four tournament comparisons while maintaining comparable reranking performance. Overall, the results demonstrate the complementary contributions of multi-modal evidence, reliability-aware aggregation, selective verification, and uncertainty routing.

\begin{table*}[t]
\centering
\setlength{\tabcolsep}{5.5pt}
\renewcommand{\arraystretch}{1.1}
\resizebox{\textwidth}{!}{
\begin{tabular}{lcccccccccc}
\toprule
\multirow{2}{*}{\textbf{Method}} &
\multicolumn{2}{c}{\textbf{University-1652}} &
\multicolumn{2}{c}{\textbf{CVUSA ($\mathrm{FoV}=70^\circ$)}} &
\multicolumn{2}{c}{\textbf{CVUSA ($\mathrm{FoV}=90^\circ$)}} &
\multicolumn{2}{c}{\textbf{CVACT-Val ($\mathrm{FoV}=70^\circ$)}} &
\multicolumn{2}{c}{\textbf{CVACT-Val ($\mathrm{FoV}=90^\circ$)}} \\
\cmidrule(lr){2-3}
\cmidrule(lr){4-5}
\cmidrule(lr){6-7}
\cmidrule(lr){8-9}
\cmidrule(lr){10-11}
& $\mathrm{R}@1$ & $\mathrm{AP}$
& $\mathrm{R}@1$ & $\mathrm{R}@5$
& $\mathrm{R}@1$ & $\mathrm{R}@5$
& $\mathrm{R}@1$ & $\mathrm{R}@5$
& $\mathrm{R}@1$ & $\mathrm{R}@5$ \\
\midrule
VP Model
& 40.79 & 52.91
& 68.30 & 86.30
& 75.20 & 89.94
& 33.44 & 54.94
& 37.59 & 57.71 \\ \hline

+ VLM Reranker (Visual-only)
& 41.53 & 53.78
& 71.20 & 87.22
& 76.51 & 90.95
& 34.25 & 54.88
& 38.53 & 58.86 \\

w/ GLM CoT
& 42.11 & 54.04
& 71.43 & 87.26
& 76.76 & 91.13
& 34.35 & 54.87
& 39.31 & 59.35 \\

w/ Qwen CoT
& 41.84 & 53.96
& 71.45 & \textbf{87.35}
& 76.81 & \textbf{91.23}
& 34.39 & 54.89
& 39.30 & 59.24 \\ \hline

w/ Majority Voting
& 40.95 & 53.65
& 71.43 & 87.33
& 76.85 & 91.20
& 34.37 & 54.87
& 39.32 & 59.53 \\

w/ Equal-Weight Fusion
& 41.33 & 53.72
& 71.38 & 87.30
& 76.81 & 91.19
& 34.59 & 55.29
& 39.34 & 59.50 \\

w/ Belief Decision
& 42.07 & 54.01
& 71.50 & 87.31
& 77.08 & 91.22
& 34.60 & 55.30
& 39.35 & 59.54 \\ \hline

+ Agentic Reranking
& 44.43 & 55.20
& 71.56 & 87.32
& 77.21 & 91.21
& 35.79 & 56.82
& 39.51 & 60.24 \\

+ Uncertainty Routing
& \textbf{45.33} & \textbf{55.79}
& \textbf{71.65} & 87.31
& \textbf{77.43} & 91.22
& \textbf{36.50} & \textbf{57.23}
& \textbf{39.73} & \textbf{60.83} \\
\bottomrule
\end{tabular}
}
\caption{Extended component ablations on our proposed GEAR of different components across University-1652, CVUSA, and CVACT-Val. The best results are marked in \textbf{bold}.}
\label{supp:tab:vlm_reranking_ablation}
\end{table*}

\subsection{More Ablations on Uncertainty Routing}
To evaluate whether the uncertainty router selects useful queries rather than introducing unnecessary interventions, we report the statistics in Table~\ref{supp:tab:routing_ablation}. 

Let $\mathcal{H}$ denote the queries routed to EGAR, $\mathcal{W}$ the queries with an incorrect initial Top-$1$ prediction, $\mathcal{C}$ the corrected queries, and $\mathcal{D}$ the degraded queries. For compact notation, we use $\mathrm{ResR}$, $\mathrm{HR}$, and $\mathrm{CP}$ to denote RescueRate, HarmRate, and CorrectionPrecision, respectively:

\begin{equation}
\begin{aligned}
\mathrm{ResR}
&=\frac{|\mathcal{C}|}{|\mathcal{W}\cap\mathcal{H}|},\\
\mathrm{HR}
&=\frac{|\mathcal{D}|}{|\mathcal{H}\setminus\mathcal{W}|},\\
\mathrm{CP}
&=\frac{|\mathcal{C}|}{|\mathcal{C}|+|\mathcal{D}|}.
\end{aligned}
\label{supp:eq:supp_routing_metrics}
\end{equation}

We compare the uncertainty-aware router with a budget-matched Random Routing strategy on University-1652. Both methods forward $1{,}032$ of the $2{,}579$ queries to EGAR, corresponding to an identical routing ratio of $40.02\%$.

Under the same verification budget, our uncertainty-aware router achieves the highest rescue rate ($\mathrm{ResR}$) of $8.05\%$, compared with $5.14\%$ for random routing. It also reduces the harm rate
($\mathrm{HR}$) from $0.51\%$ to $0.40\%$ and improves correction precision ($\mathrm{CP}$) from $93.36\%$ to $98.44\%$.

The fused-margin criterion obtains a competitive rescue rate of $7.93\%$, but introduces more harmful interventions, resulting in an HR of $1.20\%$. In contrast, uncertainty routing is more conservative,
achieving a low HR of $0.45\%$ and a high CP of $97.78\%$, while its ResR decreases to $5.46\%$. Overall, our router provides the best balance between correcting erroneous predictions and preserving
reliable ones.

In terms of overall retrieval performance, fused-margin and our uncertainty routing achieve $44.82\%$ and $44.55\%$ R@1, respectively, whereas our uncertainty-aware router reaches the best
R@1 of $45.33\%$ and AP of $55.79\%$.

Therefore, the primary benefit of uncertainty-aware routing is not merely mining more erroneous queries, but substantially improving the reliability of agentic intervention under a fixed computational budget.

\begin{table}[t!]
\centering
\small
\setlength{\tabcolsep}{2.5pt}
\renewcommand{\arraystretch}{1.0}
\begin{tabular}{@{}lccccc@{}}
\toprule
\textbf{Routing Strategy}
& \textbf{R@1} $\uparrow$
& \textbf{AP} $\uparrow$
& \textbf{ResR} $\uparrow$
& \textbf{HR} $\downarrow$
& \textbf{CP} $\uparrow$ \\
\midrule
Random Routing
& $44.11$
& $55.06$
& $5.14$
& $0.51$
& $93.36$ \\
Fused Margin
& $44.82$
& $55.55$
& $7.93$
& $1.20$
& $95.38$ \\
Fused Entropy
& $44.55$
& $55.33$
& $5.46$
& $0.45$
& $97.78$ \\ \hline
Ours
& $\mathbf{45.33}$
& $\mathbf{55.79}$
& $\mathbf{8.05}$
& $\mathbf{0.40}$
& $\mathbf{98.44}$ \\
\bottomrule
\end{tabular}
\caption{Performance (\%) Comparison of different routing strategies on University-1652. All strategies route the same number of queries to EGAR. Random-routing results are averaged over five random seeds. The best results are highlighted in \textbf{bold}.}
\label{supp:tab:routing_ablation}
\end{table}

\subsection{Parameter Sensitivity}
\begin{figure}[t!]
\centering
\includegraphics[width=0.98\linewidth]{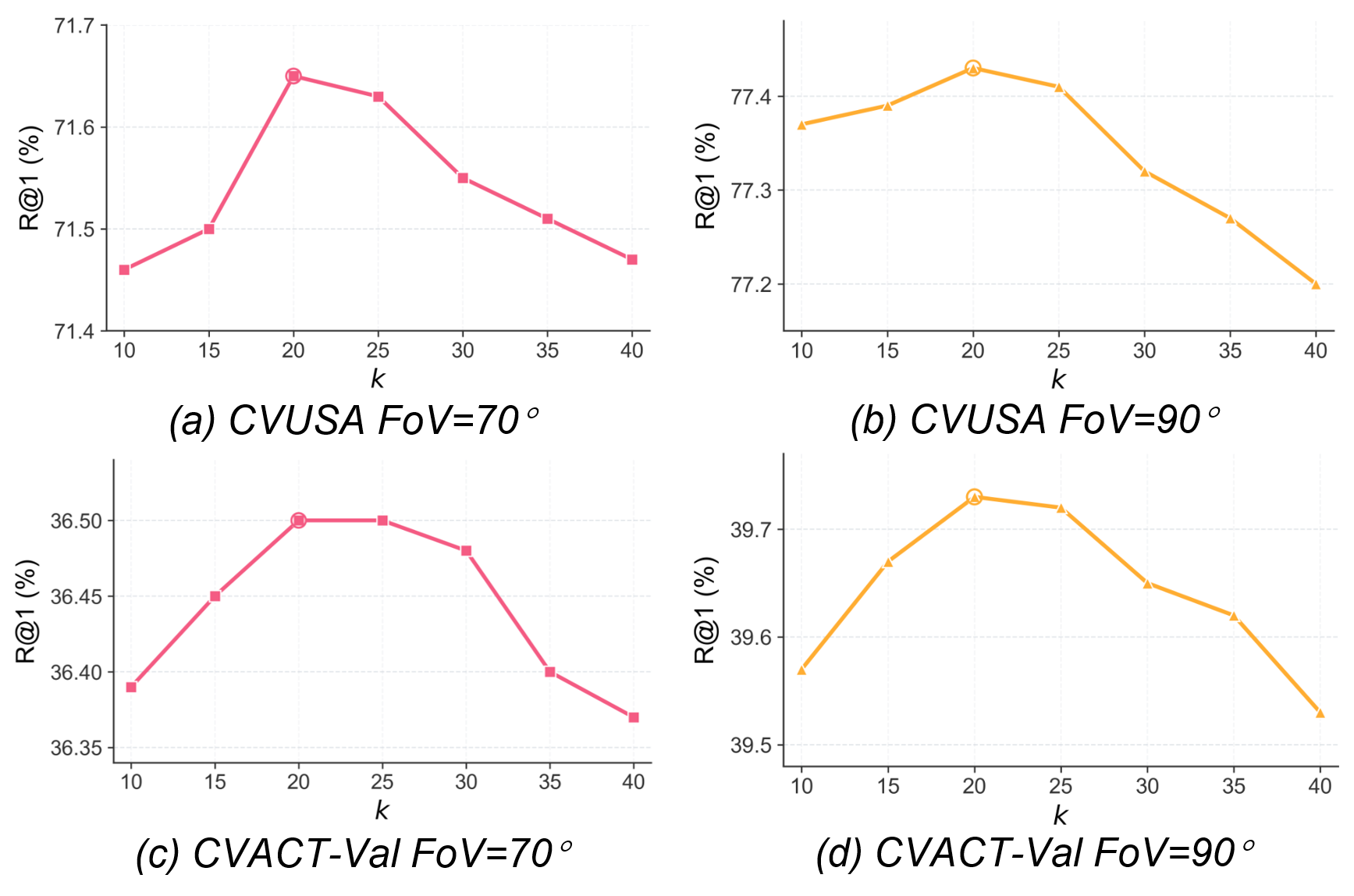}
\caption{The sensitivity analysis on the candidate size $k$ evaluated on CVUSA and CVACT-Val.}
\label{supp:fig:k}
\end{figure}

\paragraph{Candidate Size $k$.}
We first investigate the sensitivity analysis of $k$ for the candidate size. Table~\ref{supp:tab:uni_k} presents the experimental results on University-1652, where $k=20$ achieves the best performance across all metrics. Increasing $k$ from 10 to 20 consistently improves R@1 and AP, while larger candidate sets gradually reduce performance by introducing less informative distractors. In addition, we also conduct a sensitivity analysis on CVUSA and CVACT-Val in Figure~\ref{supp:fig:k}. A consistent trend is observed across both datasets: performance remains relatively stable when $k\in[15,25]$, whereas $\mathrm{R}@1$ gradually decreases as the candidate pool expands further. Accordingly, we set $k=20$ for all experiments to balance retrieval accuracy and computational efficiency.

\begin{table}[t]
\small
\centering
\setlength{\tabcolsep}{14pt}
\renewcommand{\arraystretch}{1.0}
\begin{tabular}{c|ccc}
\toprule
$k$ & $\mathrm{R}@1$ & $\mathrm{R}@5$ & $\mathrm{AP}$ \\
\midrule
10 & 44.24 & 68.66 & 55.17 \\
15 & 44.61 & 68.75 & 55.32 \\
20 & \textbf{45.33} & \textbf{68.93} & \textbf{55.79} \\
25 & 45.28 & 68.88 & 55.76 \\
30 & 45.20 & 68.86 & 55.71 \\
35 & 45.13 & 68.81 & 55.69 \\
40 & 45.00 & 68.75 & 55.65 \\
\bottomrule
\end{tabular}
\caption{Sensitivity analysis of the candidate size $k$ on University-1652. The best results are highlighted in \textbf{bold}.}
\label{supp:tab:uni_k}
\end{table}

\begin{figure}[t!]
\centering
\includegraphics[width=0.98\linewidth]{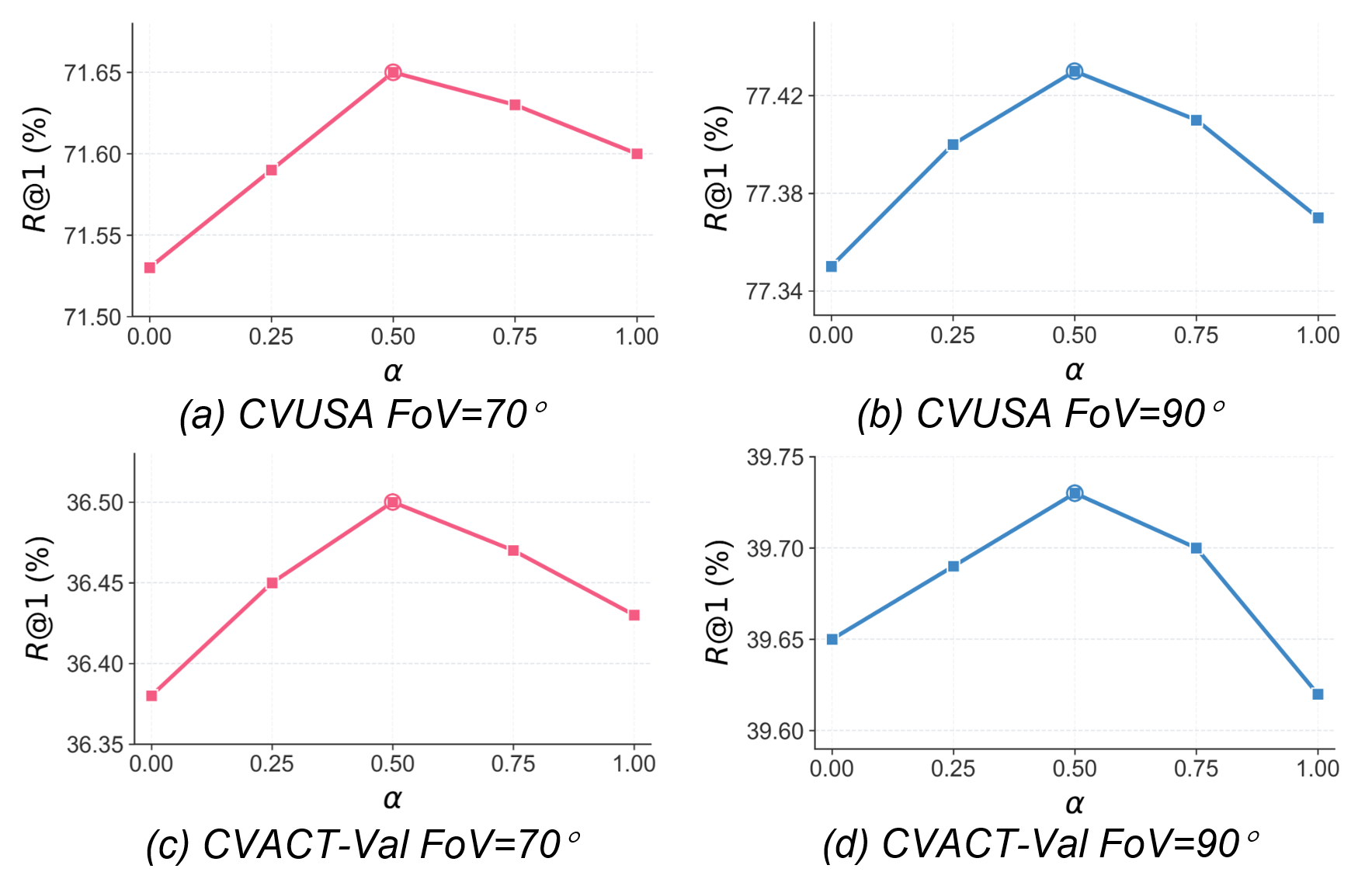}
\caption{The sensitivity analysis of the balancing factor $\alpha$ evaluated on CVUSA and CVACT-Val.}
\label{supp:fig:alpha}
\end{figure}

\paragraph{Balancing factor $\alpha$.}
We further conduct sensitivity analysis of the balancing factor $\alpha$ on both CVUSA and CVACT-Val. As shown in Figure~\ref{supp:fig:alpha}, $\alpha=0.5$ consistently achieves the highest R@1 across both datasets and FoV settings, confirming the benefit of balancing epistemic and aleatoric uncertainty. Meanwhile, R@5 varies by at most 0.03 points across all values of $\alpha$, indicating that the balancing factor primarily affects discrimination ability while preserving candidate recall. The limited overall variation further demonstrates that GEAR remains robust over a broad range of $\alpha$.

\subsection{Computational Complexity}
Query-level CoT evidence is generated once per query and cached for reuse across all Top-k candidates. Qwen3-VL-8B and GLM-4.6V-Flash require an average of 31.8 s and 35.1 s per query, respectively. This one-time evidence-construction cost is reported separately from the compact reranking and agentic-verification cost in Table S7.

In addition, we report the computational efficiency of GEAR, focusing on visual perception based retrieval and the compact VLM agent used for the agentic reranking stage. Table~\ref{supp:tab:vlm_agent_efficiency} compares the inference efficiency of compact VLM agents over 2,579 University-1652 queries. Qwen3-VL-Reranker-2B processes 0.895 queries per second in 48.02 minutes, while Qwen3-VL-2B-Instruct shows comparable efficiency. InternVL3.5-2B achieves the highest throughput of 1.838 queries per second, reducing the total time to 23.39 minutes. MiniCPM-V-4.6 similarly reaches 1.737 queries per second while requiring the lowest GPU memory of 7,248 MB, compared with approximately 11,200 MB for the other agents. These results demonstrate that GEAR supports compact VLM agents with different latency and memory profiles, enabling flexible deployment under varying computational constraints.

We also report the computational efficiency of the VP models in Table~\ref{supp:tab:vp_efficiency}. For University-1652, DINOv3 ViT-L/16 contains 303.13M parameters and requires 477.77 GFLOPs per image, achieving 62.38 FPS with 3,518 MB peak GPU memory. In comparison, HCL-Geo ConvNeXt-B is computationally lighter, with 130.10M parameters and 98.75 GFLOPs per image, and reaches 315.99 FPS, although its peak memory consumption increases to 7,850 MB. Both VP models support efficient Top-$k$ retrieval, with HCL-Geo providing higher throughput for panorama-derived CVUSA and CVACT, whereas DINOv3 accommodates the inherently limited-FoV queries of University-1652.

\begin{table}[t!]
\centering
\small
\setlength{\tabcolsep}{3.25pt}
\renewcommand{\arraystretch}{1.0}
\begin{tabular}{lccc}
\toprule
\textbf{Model} & \textbf{Total Time} & \textbf{Queries / s} & \textbf{GPU Mem} \\
\midrule
Qwen3-VL-Reranker-2B & 48.02 min & 0.895 & 11,220 MB \\
Qwen3-VL-2B-Instruct & 48.89 min & 0.879 & 11,222 MB \\
InternVL3.5-2B & 23.39 min & 1.838 & 11,232 MB \\
MiniCPM-V-4.6 (1.3B) & 24.75 min & 1.737 & 7,248 MB \\
\bottomrule
\end{tabular}
\caption{Inference efficiency and peak GPU memory of different compact VLM agents during candidate reranking and agentic verification on University-1652.}
\label{supp:tab:vlm_agent_efficiency}
\end{table}

\begin{table}[t!]
\centering
\small
\setlength{\tabcolsep}{5pt}
\resizebox{\linewidth}{!}{
\begin{tabular}{lcccc}
\toprule
\textbf{Method} &
\textbf{Params (M)} &
\textbf{FLOPs (G)} &
\textbf{GPU Memory} &
\textbf{FPS} \\
\midrule
DINOv3 ViT-L/16   & 303.13 & 477.77 & 3,518 MB & 62.38  \\
HCL-Geo ConvNeXt-B & 130.10 & 98.75 & 7,850 MB & 315.99 \\
\bottomrule
\end{tabular}
}
\caption{Computational efficiency of the VP models. Parameters and FLOPs are reported per model.}
\label{supp:tab:vp_efficiency}
\end{table}

\section{Qualitative Results}
\label{supp:sec:qualitative}

\subsection{Effect of Evidence Verification}
\begin{figure}[t!]
\centering
\includegraphics[width=0.98\linewidth]{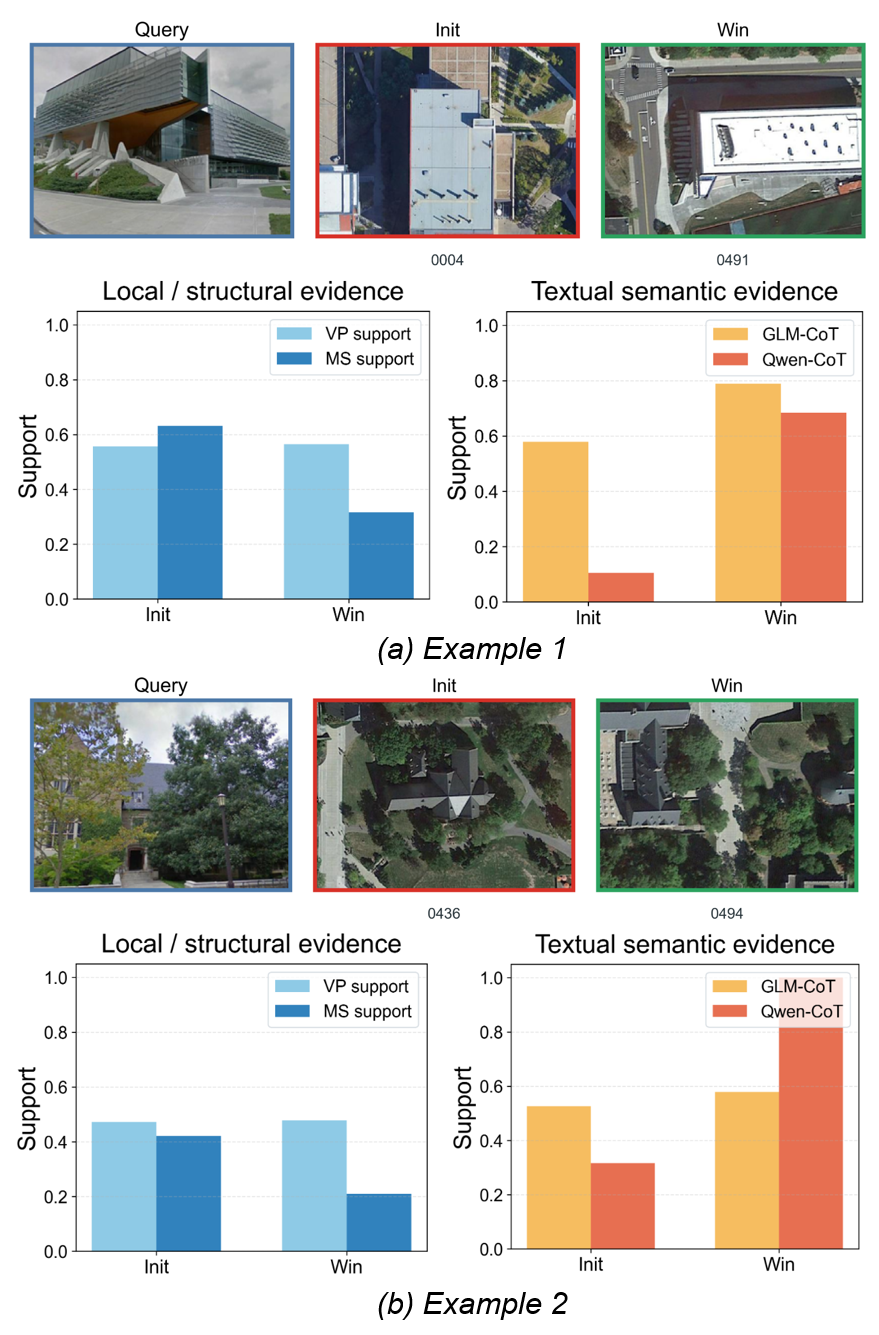}
\caption{Illustration of two samples corrected by Evidence Verification. Each example shows the retrieval results with street-view query, initial top-1 retrieval (red), accepted winner (green), and corresponding VP/ MS support and GLM-/Qwen-CoT support. The contrasting evidence patterns highlight EGAR’s multi-source verification.}
\label{supp:fig:evi}
\end{figure}

We further validate the effect of Evidence Verification on successful corrections in Figure~\ref{supp:fig:evi}. For High-Uncertainty queries, each qualitative example condenses the EGAR trajectory into the initial hypothesis and the accepted winner, while the accompanying panels report VP (Visual Perception) / MS (Multi-Scale, Local Structural Consistency) support and VLM (GLM / Qwen) textual semantic support together with the final verification decision. This compact layout makes the evidence-guided correction auditable and distinguishes it from simple score reordering. 

In Example 1, the VP support remains comparable between Initial Top1 and Winner, whereas both textual cues from Qwen / GLM provide stronger support for the winner. Although the two buildings exhibit highly similar visual appearances, subtle differences remain in their surrounding details, such as the pavement patterns. In Example 2, the Initial Top-1 and Tournament Winner remain difficult to distinguish based solely on their visual appearance. The VP evidence again changes only slightly, while VLM-CoT (Qwen) support increases substantially and VLM-CoT (GLM) provides complementary support.  Notably, MS support does not increase uniformly in either case, demonstrating that the correction is not caused by artificially raising all source scores. Instead, EGAR accepts the replacement only after verification and uncertainty reduction, with the uncertainty decreasing from 0.571 to 0.163 in Example 1 and from 0.726 to 0.313 in Example 2.

\subsection{Failure Case Analysis}

\begin{figure}[h]
\centering
\includegraphics[width=0.98\linewidth]{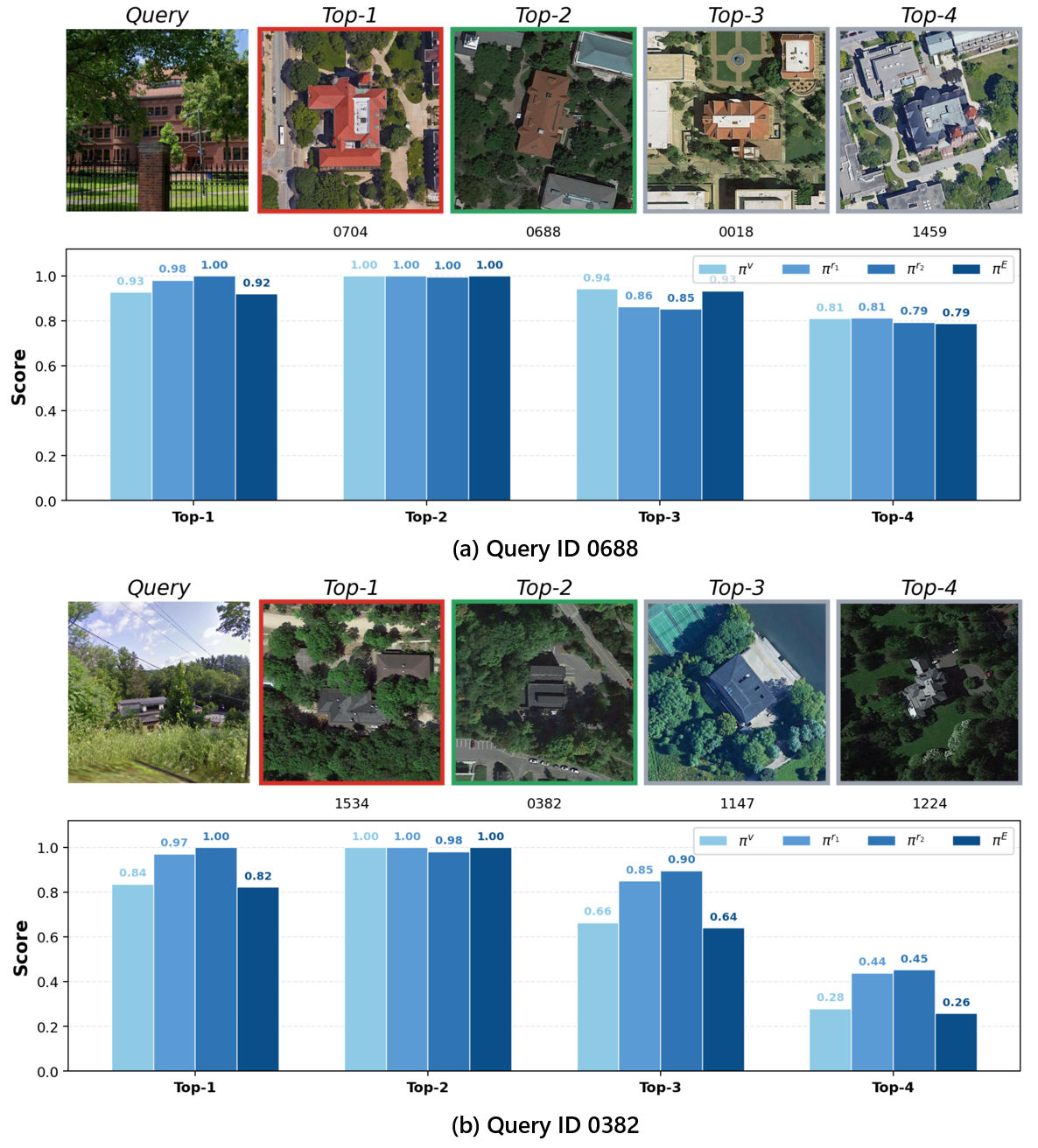}
\caption{Examples of the failure cases on University-1652.}
\label{supp:fig:failure_cases}
\end{figure}

Figure~\ref{supp:fig:failure_cases} illustrates two residual failure modes of GEAR. For Example 1, several individual sources provide competitive support for the correct candidate, but the challenger does not obtain a sufficient relative verification gain to satisfy the conservative acceptance criterion. For Example 2, the routing score remains below the High-Uncertainty threshold, and additional agentic verification is therefore not activated. These cases reveal two limitations of the current framework: insufficient verification margins for difficult candidate pairs and missed routing of potentially correctable queries.

Importantly, these examples do not indicate that the final fused belief already ranks the ground-truth candidate first; instead, they show that partial source-level evidence may remain insufficient to alter the final decision.

\section{Discussion}
\label{supp:sec:discussion}
Limited-FoV cross-view geo-localization is important for navigation, mapping, remote sensing, and positioning in GPS-denied environments. Beyond visual representation learning, GEAR introduces agentic reranking as a complementary paradigm for resolving ambiguity among retrieved candidates. By allocating additional VLM reasoning according to predictive uncertainty and conditioning ranking revisions on verified evidence, GEAR combines efficient visual retrieval with fine-grained, evidence-grounded decision-making. This training-free and model-agnostic design further supports different visual backbones and VLM agents. More broadly, this work highlights agentic reranking as a promising direction for reliable and computationally adaptive cross-view localization under incomplete visual observations.

Furthermore, an uncertainty-aware framework is introduced to improve the reliability of reranking with two critical components. Epistemic and aleatoric uncertainty are interpreted operationally rather than as an identifiable probabilistic decomposition. Epistemic uncertainty characterizes insufficient or conflicting multi-source evidence, whereas aleatoric uncertainty provides a compact proxy for residual ambiguity among retrieved candidates. These two components therefore serve as complementary uncertainty routing signals that determine whether a query requires additional agentic reranking.

GEAR leaves several directions for further extension. As a two-stage agentic reranking framework, its initial search space is determined by the candidate recall of the VP model, allowing GEAR to directly benefit from stronger visual backbones or adaptive candidate selection. The quality of geo-contextual evidence is also influenced by the pretrained VLMs. However, entropy-based evidence aggregation and evidence verification reduce the effect of unreliable cues, while VLM CoT combinations may provide further improvements. Although the current thresholds remain stable within moderate ranges, lightweight recalibration may be beneficial under substantial distribution shifts. Finally, selective routing reduces the incremental pairwise-comparison and verification overhead by restricting these operations to uncertain queries. Query-level CoT generation remains the dominant computational cost, which may be further reduced through evidence distillation or LLM latent reasoning models.


\bibliography{aaai2027}


\end{document}